\documentclass{article}

\PassOptionsToPackage{numbers,compress}{natbib}

\usepackage[main,final]{neurips_2026}

\usepackage[utf8]{inputenc}
\usepackage[T1]{fontenc}
\usepackage{hyperref}
\usepackage{url}
\usepackage{xurl}
\usepackage{booktabs}
\usepackage{amsfonts}
\usepackage{amssymb}
\usepackage{amsmath}
\usepackage{amsthm}
\usepackage{nicefrac}
\usepackage{microtype}
\usepackage{xcolor}
\usepackage{graphicx}
\usepackage{caption}
\usepackage{multirow}
\usepackage{array}
\usepackage{wrapfig}
\usepackage{placeins}

\newcommand{\best}[1]{\textcolor{red}{#1}}
\newcommand{\second}[1]{\textcolor{blue}{#1}}

\title{Rate-Constrained Edge Metadata for Sender–Receiver Generative Video Super-Resolution}

\author{
  Jiaqi Guo$^{1}$ \quad Mingzhen Li$^{1}$ \quad
  Haohong Wang$^{2}$ \quad Aggelos K. Katsaggelos$^{1}$ \\
  \textnormal{$^{1}$Department of Electrical and Computer Engineering} \\
  \textnormal{Northwestern University, Evanston, Illinois, USA} \\
  \textnormal{$^{2}$TCL} \\
  \texttt{jiaqi.guo@northwestern.edu},
  \texttt{mingzhen.li@northwestern.edu} \\
  \texttt{haohong.wang@tcl.com},
  \texttt{a-katsaggelos@northwestern.edu}
}

\begin{document}

\maketitle

\begin{abstract}
Real-world television and streaming pipelines often deliver compressed HD video to increasingly capable displays, making video super-resolution (VSR) both practically important and fundamentally ambiguous. Many generative VSR methods are formulated as receiver-only reconstruction, requiring the model to infer missing high-frequency structures from degraded pixels alone. We propose MetaVSR, a rate-accounted sender--receiver collaborative framework that transmits compact structural edge metadata as bitrate-constrained side information for generative VSR. MetaVSR builds on a one-step video diffusion transformer and encodes both the low-quality video and transmitted metadata through the native 3D VAE, enabling token-level fusion within the original DiT attention blocks without additional control branches. We further introduce a rate-aware Canny edge metadata selection strategy that allocates metadata bits to structurally challenging regions, and evaluate reconstruction quality under matched total transmission budgets that include both compressed video and metadata.  Across five public VSR benchmarks, MetaVSR shows that budgeted sender-side structural metadata can improve reconstruction over the receiver-only DOVE-5B baseline, increasing PSNR by 1.03 dB and SSIM by 0.055 on average while using a smaller 2B backbone. On MetaSPS, our rate--distortion evaluation shows approximately 20\% rate saving under light-noise degradation and more than 50\% under heavy-noise degradation compared with a no-metadata generative baseline. These results support bitrate-efficient VSR with Canny edge metadata within the evaluated DOVE/CogVideoX receiver family; the allocation benefit depends on the total budget and degradation. The code is available at \url{https://github.com/GuoJiaqi-1020/MetaVSR}.
\end{abstract}

\section{Introduction}
\label{sec:introduction}

Modern video delivery creates an information asymmetry between sender and receiver: the sender can access high-quality source frames before compression, bitrate adaptation, and platform-specific formatting, while the receiver observes a degraded low-resolution stream. This asymmetry is relevant to television and streaming pipelines, where high-resolution displays motivate enhancement of bandwidth-constrained video~\cite{cta4kUHD2024,rokuStreamingSpec}. Our experiments evaluate 720p reconstruction, with 4K serving only as application motivation.

\begin{figure}[t]
  \centering
  \includegraphics[width=0.9\linewidth]{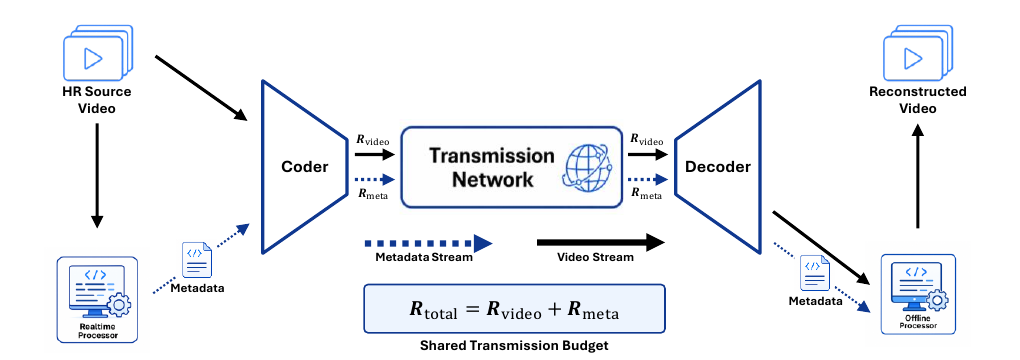}
  \caption{Sender--receiver system. The sender codes the LQ base stream and selected Canny edges extracted from HR frames. The receiver decodes both streams to reconstruct HR video. The independently decodable base stream and metadata share $R_{\mathrm{total}}=R_{\mathrm{video}}+R_{\mathrm{meta}}$.}
  \label{fig:sender_receiver}
\end{figure}

This setting suggests that video enhancement should not be modeled purely as receiver-side post-processing. We ask a transmission-aware question: under a fixed total bitstream budget, should all bits be spent on the compressed base video, or should some be reserved for compact sender-side structural metadata? We formulate VSR as a sender--receiver collaborative reconstruction problem, as illustrated in Figure~\ref{fig:sender_receiver}. The sender extracts and codes Canny edges before transmission, while the receiver combines decoded edges with the LQ stream to guide high-resolution reconstruction. The conventional base remains independently decodable, and metadata is an optional enhancement stream whose coded size is included in the total budget.

Most existing VSR methods formulate reconstruction as a receiver-only inference task, where all missing details must be inferred from degraded pixels alone. Although recent generative video models provide strong priors for plausible textures and motion, this formulation remains intrinsically ambiguous under compression and downsampling. Fine edges, small text, object boundaries, repeated patterns, and temporally varying structures may be suppressed before reconstruction begins. As a result, a powerful generator may synthesize visually realistic details, but can also hallucinate incorrect structures or introduce temporal inconsistency.

Under the sender--receiver perspective, the question is how to allocate a limited transmission budget between the compressed video and auxiliary metadata. Informative metadata can reduce reconstruction ambiguity by providing structural constraints that are difficult to recover from degraded pixels alone. However, metadata consumes bits otherwise available to the base video, so its benefit must be evaluated under the same total transmission budget. We focus on Canny edges as a compact and efficiently compressible structural signal, enabling a controlled analysis of metadata cost versus reconstruction gain.

Based on this motivation, we introduce MetaVSR, a metadata-guided generative VSR framework for sender--receiver collaborative reconstruction. MetaVSR builds on a one-step video diffusion backbone and treats metadata as a first-class side-information stream rather than a free auxiliary input. The receiver encodes both the low-quality video and decoded Canny edge metadata through the native 3D VAE/tokenization pathway of the video diffusion transformer, allowing metadata tokens to interact with video tokens through the original DiT attention blocks. This design avoids a separate control branch. Empirical validation is restricted to Canny edges and the DOVE/CogVideoX family; other modalities or backbones generally require adaptation. We evaluate MetaVSR under a rate--distortion framework that explicitly accounts for both compressed video bitrate and transmitted metadata bitrate.

Our core contribution is a rate-accounted sender--receiver generative VSR formulation and controlled evaluation of video--metadata allocation under a shared transmission budget.

Our main contributions are:
\begin{itemize}
  \item \textbf{Budgeted sender--receiver VSR formulation.} We formulate generative VSR as a collaborative reconstruction problem under a matched total bitstream budget, where the receiver reconstructs HR video from both a compressed base stream and bitrate-constrained sender-side metadata.

  \item \textbf{Generative receiver implementation.} We implement metadata-conditioned VSR that encodes both low-quality video and decoded metadata through the native 3D VAE and fuses them as tokens inside the original DiT attention blocks, without adding a separate control branch.

  \item \textbf{Budgeted Canny edge allocation.} We study a sender-side edge selection strategy that allocates metadata bits to regions where the compressed base stream is least informative, making metadata a controllable part of the transmission budget.

  \item \textbf{Rate--distortion evaluation.} We evaluate MetaVSR under matched budgets where $R_{\mathrm{total}} = R_{\mathrm{video}} + R_{\mathrm{meta}}$, showing that compact structural metadata can improve reconstruction quality and rate efficiency compared with receiver-only generative VSR.

  \item \textbf{Targeted MetaSPS benchmark.} We provide a sports-video benchmark and aligned metadata resources for studying transmission-aware reconstruction; Canny edges are the experimentally validated modality.
\end{itemize}

\section{Related Work}
\label{sec:related_work}

\subsection{Video Super-Resolution}
\label{sec:related_vsr}

Video super-resolution (VSR) extends image SR to spatio-temporal reconstruction, where models must recover high-frequency details while maintaining temporal coherence across frames. Classical deep VSR methods improve reconstruction through temporal propagation, motion alignment, recurrent aggregation, sliding-window fusion, or transformer-based modeling~\cite{tao2017detail,yi2019pfnl,chan2022basicvsr++,liang2024vrt}. Real-world VSR further addresses complex degradations using paired real data, synthetic degradation pipelines, or architecture-level robustness~\cite{yang2021realvsr,chan2022realbasicvsr,wang2023mvsr4x}. However, most existing methods remain receiver-only: all missing details must be inferred from the degraded low-resolution stream after compression and downsampling. Recent generative VSR methods introduce diffusion priors to improve perceptual realism under severe degradation, including Upscale-A-Video, MGLD-VSR, STAR, and the one-step DOVE framework~\cite{zhou2024upscale,yang2024motion,xie2025star,chen2025dove,yang2024cogvideox}. While these methods can synthesize visually plausible textures, the reconstruction remains fundamentally ambiguous when transmission artifacts remove fine edges, small text, object boundaries, and temporal details before recovery. In contrast, our work formulates VSR as a sender--receiver collaborative reconstruction problem, where compact metadata extracted before transmission is delivered as side information under a matched total bitrate budget, reducing reconstruction uncertainty without replacing the standard low-resolution video stream.

\subsection{Conditioned Restoration and Metadata-Guided Reconstruction}
\label{sec:related_metadata}

Auxiliary information has been widely used to reduce the ambiguity of super-resolution when low-resolution pixels alone are insufficient. Prior image SR methods exploit edge maps to sharpen boundaries~\cite{yang2017degree,kim2018sredgenet}, semantic maps to modulate class-aware textures~\cite{wang2018sftgan}, and reference images to transfer external high-frequency details~\cite{zhang2019srntt,yang2020ttsr}. DiffBIR~\cite{lin2024diffbir} studies blind restoration with a generative diffusion prior, and FullDiT~\cite{ju2025fulldit} uses full attention for multi-modal video control. Native token fusion is therefore an implementation choice rather than a new conditioning principle. More recently, diffusion conditioning frameworks such as ControlNet and T2I-Adapter have shown that heterogeneous spatial controls, including edges, depth, and segmentation, can effectively guide pretrained generative models~\cite{zhang2023controlnet,mou2023t2iadapter}. However, these methods typically assume that the guidance signal is locally available and free to use, rather than treating it as a compressed, temporally aligned, and transmittable side-information stream. In contrast, our work studies metadata-guided VSR in a sender--receiver setting, where compact structural metadata is transmitted together with the compressed video and fused at the receiver under a matched total bitrate budget, connecting conditional reconstruction with practical rate--distortion-constrained delivery.

\subsection{Rate-Aware VSR and Generative Communication}

Rate-aware sender--receiver VSR already exists: LiveNAS~\cite{kim2020livenas}, SRVC~\cite{khani2021srvc}, DeepStream~\cite{amirpour2025deepstream}, and STDO~\cite{li2023stdo} use content-adaptive SR, online learning, training patches, or model-update payloads. Generative semantic communication transmits compact semantic information for diffusion reconstruction~\cite{grassucci2023gesco,yin2026semantic}. SPIC~\cite{pezone2024spic} conditions diffusion image reconstruction on an LR image and segmentation map; DiSCo~\cite{wang2026disco} codes degraded video, text, and optional sketches or poses. Thus neither collaborative SR nor transmitted generative guidance is new. MetaVSR studies their joint use in fixed-scale generative VSR: an independently decodable LR base stream, optional HR-derived aligned Canny metadata, explicit accounting of both coded sizes, and controlled all-video versus video-plus-metadata allocation within one receiver family. Direct-HR coding and learned codecs provide complementary system-level references; same-protocol learned-codec comparisons are not completed here.

\subsection{Efficient Diffusion Backbones for Video Restoration}
\label{sec:related_efficient_diffusion}

Diffusion models offer strong generative priors for restoration, but their iterative sampling process introduces substantial latency for video enhancement. Existing acceleration strategies reduce this cost through faster samplers and solvers~\cite{song2021ddim,lu2022dpmsolver,zhao2023unipc}, or by training few-step and one-step generators via distillation or consistency learning~\cite{salimans2022progressive,song2023consistency,luo2023lcm,sauer2023add}. In VSR, DOVE recently adapts CogVideoX into a one-step real-world VSR model through latent--pixel training~\cite{chen2025dove,yang2024cogvideox}. Our work adopts this efficient one-step generative backbone as the receiver-side engine, but focuses on a different problem: how compact transmitted metadata can reduce reconstruction ambiguity under a matched bitrate budget.

\section{Method}
\label{sec:method}

\subsection{Overview and one-step VSR backbone}

We use LQ for the degraded input video, including its LR spatial resolution; HR denotes the target high-resolution video. MetaVSR uses CogVideoX-2B as the receiver-side generative VSR backbone and follows the one-step adaptation strategy introduced in DOVE~\cite{chen2025dove}. CogVideoX consists of a 3D causal VAE, with encoder $\mathcal{E}$ and decoder $\mathcal{D}$, and a Transformer velocity predictor $v_{\theta}$ operating in the latent space. Given a degraded low-quality video sequence $x_{\mathrm{lq}}$, we resize it to the target spatial resolution and encode it as $z_{\mathrm{lq}}=\mathcal{E}(x_{\mathrm{lq}})$. Following the one-step generative super-resolution formulation, $z_{\mathrm{lq}}$ is treated as a noisy latent at timestep $t$, and the restored latent is estimated by
\begin{equation}
z_{\mathrm{sr}}
= \sqrt{\bar{\alpha}_t}\,z_{\mathrm{lq}}
- \sqrt{1-\bar{\alpha}_t}\;v_{\theta}(z_{\mathrm{lq}}, c, t),
\label{eq:onestep_vpred}
\end{equation}
where $t$ is the diffusion timestep, $\bar{\alpha}_t$ is the cumulative diffusion noise-schedule coefficient, $\theta$ denotes the velocity-predictor parameters, and $c$ contains text prompts and transmitted metadata. The final output is decoded as $x_{\mathrm{sr}}=\mathcal{D}(z_{\mathrm{sr}})$.

During training, we adopt the two-stage optimization strategy of DOVE~\cite{chen2025dove}: the model is first adapted in the latent space by matching the predicted latent to the high-resolution latent, and is then refined in the pixel space using reconstruction, perceptual, and video temporal-consistency losses. Details of the latent--pixel training strategy are provided in Appendix~\ref{sec:appendix_backbone_adaptation}.

\subsection{Unified Token Representation for Metadata Conditioning}
\label{sec:metadata_conditioning}

\begin{wrapfigure}[19]{l}{0.45\textwidth}
  \centering
  \vspace{-1.7em}
  \includegraphics[width=0.40\textwidth]{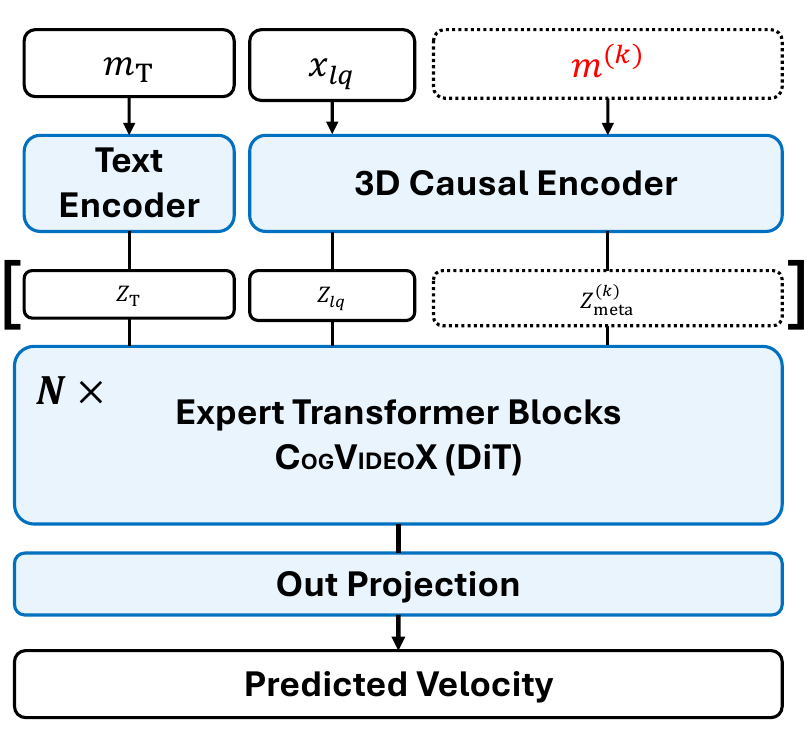}
  \caption{Unified metadata conditioning by encoding visual and metadata inputs into a shared latent token space.}
  \label{fig:meta_data_conditioning}
\end{wrapfigure}

To incorporate transmitted side information into generative reconstruction, we represent each metadata stream $m^{(k)}$ as an image-like tensor and encode it with the same 3D VAE encoder used for the visual input. Here $k$ indexes the $K$ metadata streams; this work uses Canny edge metadata ($K=1$):
\begin{equation}
z_{\mathrm{meta}}^{(k)} = \mathcal{E}(m^{(k)}),
\qquad k=1,\ldots,K.
\label{eq:meta_vae}
\end{equation}
This maps the metadata into the same latent space as the visual input. Here lowercase $z$ denotes a VAE latent and uppercase $Z$ denotes a DiT token sequence. We apply the native patch embedding to $z_{\mathrm{lq}}$ and $z_{\mathrm{meta}}^{(k)}$ to obtain token sequences, and concatenate textual, visual, and metadata tokens as:
\begin{equation}
\mathbf{Z} = [Z_{\mathrm{T}}; Z_{\mathrm{lq}}; Z_{\mathrm{meta}}],
\end{equation}
where $Z_{\mathrm{T}}$ denotes the text tokens, $Z_{\mathrm{lq}}$ denotes the low-quality video tokens, and $Z_{\mathrm{meta}}=[Z_{\mathrm{meta}}^{(1)};\dots;Z_{\mathrm{meta}}^{(K)}]$ contains all available metadata tokens. The concatenated sequence is processed by the original DiT backbone:
\begin{equation}
\mathbf{H}^{(\ell+1)} = \mathrm{DiTBlock}^{(\ell)}(\mathbf{H}^{(\ell)};t),
\end{equation}
where $\mathbf{H}^{(0)}=\mathbf{Z}$, $\ell$ indexes DiT layers, and $\mathbf{H}^{(\ell)}$ denotes the hidden state. Thus, metadata conditioning is realized through native joint self-attention, allowing structural side information to interact directly with visual tokens without additional conditioning branches or external fusion networks.

\paragraph{Position-aware metadata fusion.}
CogVideoX-2B uses fixed 3D sinusoidal positional encodings for visual tokens. Since the transmitted metadata is spatially and temporally aligned with the decoded video, each metadata token is assigned the same positional index as its paired visual token. This position-sharing design preserves correspondence between the low-quality input and metadata, enabling the DiT backbone to fuse side information at the correct spatial-temporal locations.

\subsection{Rate-Aware Edge Selection for Super-Resolution}
\label{sec:canny_select}

\begin{figure}[ht]
  \centering
  \includegraphics[width=0.94\linewidth]{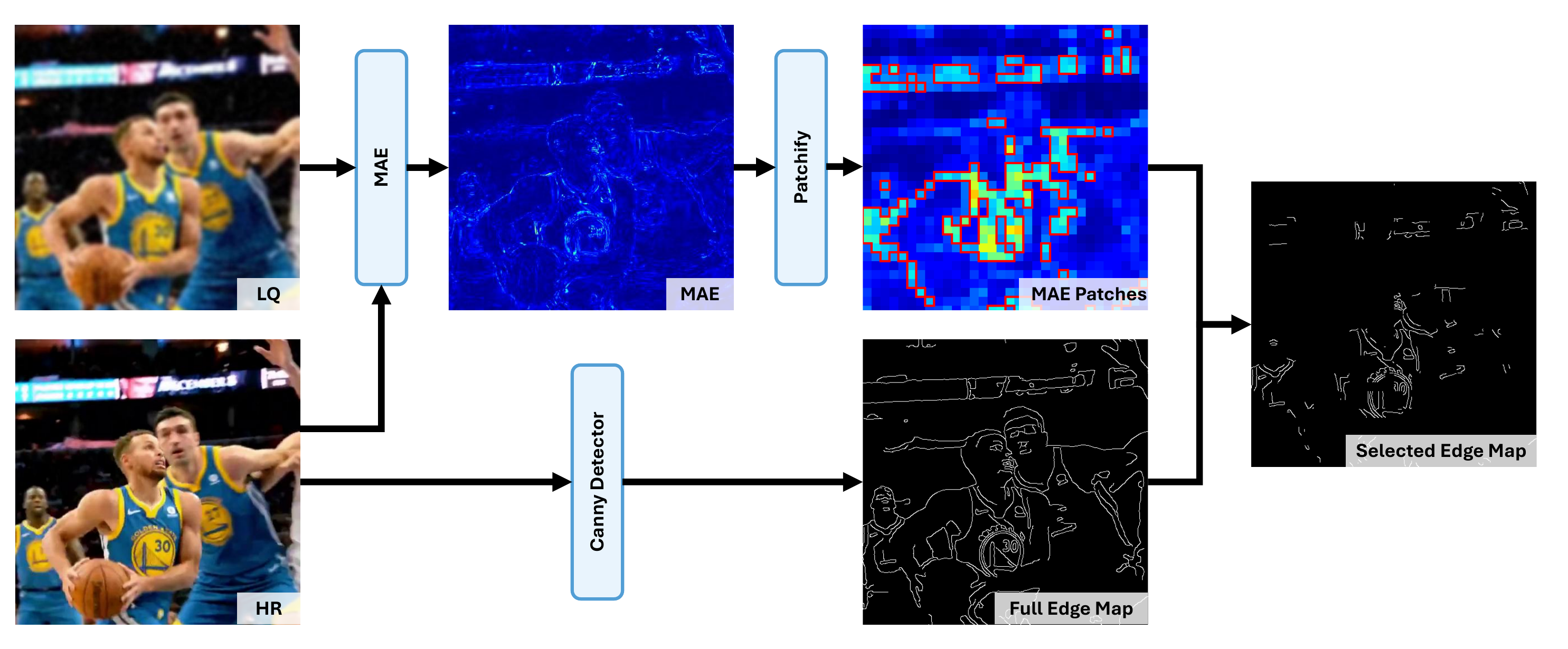}
  \caption{Illustration of the proposed rate-aware Canny edge metadata selection strategy for selecting transmitted Canny edge metadata under a constrained transmission budget.}
  \label{fig:edge_selection}
\end{figure}

Metadata-free VSR tends not to do well in regions where the low-quality input loses structural information, such as object boundaries, fine textures, and motion-dependent details. We therefore avoid transmitting dense Canny edge metadata over the entire frame and instead allocate metadata bits to spatial regions where the upsampled low-quality input differs most from the high-resolution source, as illustrated in Fig.~\ref{fig:edge_selection}. Let $X_t$ and $Y_t$ denote the HR and LQ frames at time $t$. We first bicubically upsample $Y_t$ to the HR resolution and compute a single-channel error map $E_t$ using the mean absolute RGB difference between $X_t$ and the upsampled LQ frame. Here $(u,v)$ indexes pixels, $H,W$ are HR height and width, and $P$ is patch side length. The error map is partitioned into non-overlapping $P\times P$ patches $\{\Omega_k\}$, with $|\Omega_k|$ pixels in patch $k$ and mean mismatch score
\begin{equation}
s_t(k)=\frac{1}{|\Omega_k|}\sum_{(u,v)\in\Omega_k} E_t(u,v).
\label{eq:edge_mismatch}
\end{equation}
Given a selection ratio $\rho\in(0,1]$, we rank all patches by $s_t(k)$ and select the top $\rho$ fraction as structurally important. The selected patches are expanded into a binary spatial mask $M_t^{\rho}\in\{0,1\}^{H\times W}$. We then extract a Canny edge map $C_t$ from the HR frame using fixed hyperparameters and obtain the transmitted sparse Canny edge metadata by
\begin{equation}
\widetilde{C}_t^{\rho}=C_t\odot M_t^{\rho},
\label{eq:selected_edges}
\end{equation}
where $\odot$ denotes element-wise multiplication. This operation preserves edge information only in high-mismatch regions, concentrating the metadata budget on areas where the LQ input is least informative. The selection ratio $\rho$ provides a direct bitrate-control knob: smaller $\rho$ yields sparser metadata and lower transmission cost, while $\rho=100\%$ corresponds to transmitting the dense Canny edge map.

\subsection{MetaSPS Dataset and Metadata Pipeline}

We develop a multi-modality metadata extraction pipeline to build MetaSports (MetaSPS), a targeted benchmark of 49 sports clips spanning basketball, American football, tennis, and combat sports, each standardized to 32 frames at 8 fps and 1280$\times$720 pixel resolution. MetaSPS tests whether coded source-derived structure is worth its cost under a shared budget, rather than providing a scale contribution or a universally harder VSR dataset. Appendix~\ref{sec:metasps_role} explains the benchmark motivation and its role relative to conventional VSR datasets. The associated extraction pipeline produces aligned skeleton, 3D pose, ROI contour, depth, and edge metadata for direct benchmark reuse and transfer to similar datasets. In this paper, we use Canny edge metadata as the primary validated metadata channel, while the remaining metadata streams are benchmark resources for future metadata-guided restoration research. Detailed extraction steps are provided in Appendix~\ref{sec:metadata-extraction} and summarized in Fig.~\ref{fig:extraction_pipeline}.

\section{Experiments}
\label{sec:experiments}

\noindent\textbf{Training setting.}
We fine-tune CogVideoX-2B on a mixed training corpus constructed from DIV2K~\cite{agustsson2017ntire} and HQ-VSR~\cite{chen2025dove}. All experiments are implemented in PyTorch and trained on four NVIDIA A100 GPUs. Training and evaluation settings, including dataset preparation, optimizer settings, schedules, batch size, and degradation settings, are provided in Appendix~\ref{sec:compute_details}. 

\noindent\textbf{Simulation of practical video transmission.}
To model practical transmission-oriented degradation, we compress low-quality video inputs with H.264~\cite{schwarz2007overview}, a widely used non-learning-based codec in streaming and broadcasting. We vary the quantization parameter (QP) to simulate different bitrate conditions for the transmitted low-quality video stream.

\noindent\textbf{Canny edge metadata compression.}
We compress binary Canny edge metadata with JBIG2~\cite{itut2000t88}, a standard codec for binary images. We control the metadata bitrate by varying the amount of selected Canny edge metadata as described in Sec.~\ref{sec:canny_select}. JBIG2 also improves compression by exploiting repeated edge patterns across neighboring frames.

\noindent\textbf{Transmission budget notation.}
We denote the total transmitted bitstream by
\begin{equation}
R_{\mathrm{total}} = R_{\mathrm{video}} + R_{\mathrm{meta}},
\end{equation}
where $R_{\mathrm{video}}$ and $R_{\mathrm{meta}}$ denote the measured coded video and metadata sizes for the same evaluated sequences, reported in bytes (B).

\subsection{Baseline Comparison}

\begin{figure*}[!htbp]
  \centering
  \includegraphics[width=\textwidth]{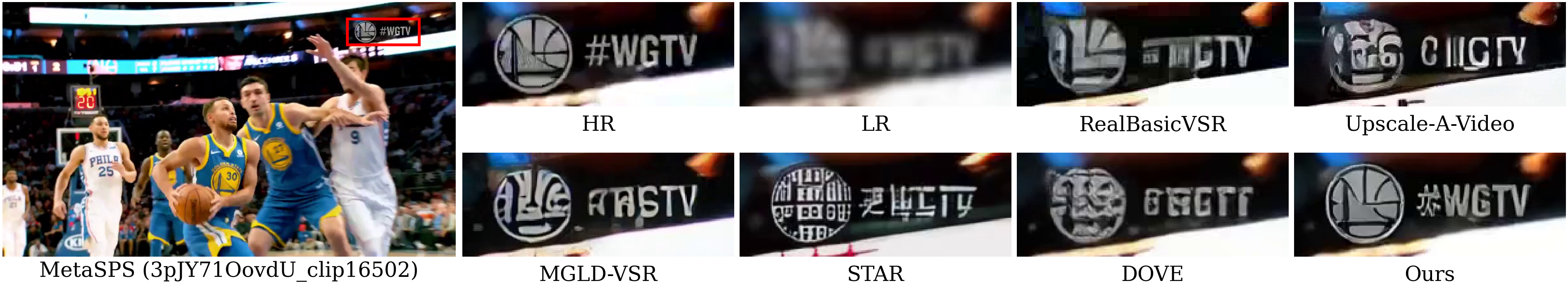}
  \vspace{4pt}
  \includegraphics[width=\textwidth]{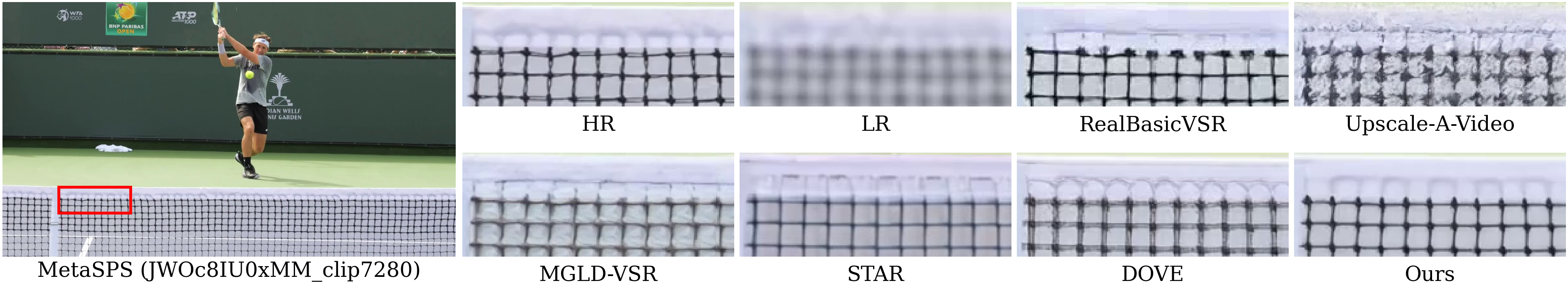}
  \caption{Comparison with Receiver-Only VSR Baselines under Budgeted Metadata.}
  \label{fig:visual_comparison}
\end{figure*}

\begin{table*}[t]
  \centering
  \fontsize{7.5}{9}\selectfont
  \setlength{\tabcolsep}{2.5pt}
  \renewcommand{\arraystretch}{1.12}
  \caption{Quantitative comparison with current state-of-the-art methods on UDM10, SPMCS, YouHQ40, RealVSR, MVSR4$\times$, and MetaSPS.}
  \label{tab:baseline_comparison}
  \begin{tabular*}{\linewidth}{@{\extracolsep{\fill}}ll|>{\centering\arraybackslash}p{1.35cm}*{5}{c}|>{\centering\arraybackslash}p{1.45cm}c@{}}
    \toprule
    \multirow[c]{1}{*}{Dataset} & \multirow[c]{1}{*}{Metric}
      & \shortstack{No-meta\\allocation\\{\tiny\textbf{Total Rate}}\\{\tiny(Video / Meta)}}
      & \shortstack{RealBasic\\VSR\\\cite{chan2022realbasicvsr}}
      & \shortstack{Upscale-A-\\Video\\\cite{zhou2024upscale}}
      & \shortstack{MGLD-\\VSR\\\cite{yang2024motion}}
      & \shortstack{STAR\\\cite{xie2025star}}
      & \shortstack{DOVE-\\5B\\\cite{chen2025dove}}
      & \shortstack{MetaVSR\\allocation\\{\tiny\textbf{Total Rate}}\\{\tiny(Video / Meta)}}
      & \shortstack{MetaVSR-\\2B\\(ours)} \\
    \midrule
    \multirow[c]{5}{*}{UDM10}
      & PSNR $\uparrow$     & \multirow[c]{5}{*}{\shortstack{\textbf{2687}\\(2687 / 0)}} & 24.13 & 21.72 & 24.23 & 23.47 & \second{26.48} & \multirow[c]{5}{*}{\shortstack{\textbf{2238}\\(2097 / 142)}} & \best{28.17} \\
      & SSIM $\uparrow$     & & 0.6801 & 0.5913 & 0.6957 & 0.6804 & \second{0.7827} & & \best{0.8301} \\
      & LPIPS $\downarrow$  & & 0.3908 & 0.4116 & 0.3272 & 0.4242 & \second{0.2696} & & \best{0.2236} \\
      & DISTS $\downarrow$  & & 0.2067 & 0.2230 & 0.1677 & 0.2156 & \second{0.1492} & & \best{0.1198} \\
      & CLIP-IQA $\uparrow$ & & 0.3494 & \second{0.4697} & 0.4557 & 0.2417 & \best{0.5107} & & 0.4061 \\
    \midrule
    \multirow[c]{5}{*}{SPMCS}
      & PSNR $\uparrow$     & \multirow[c]{5}{*}{\shortstack{\textbf{1470}\\(1470 / 0)}} & 22.17 & 18.81 & 22.39 & 21.24 & \best{23.11} & \multirow[c]{5}{*}{\shortstack{\textbf{1377}\\(1147 / 230)}} & \second{22.67} \\
      & SSIM $\uparrow$     & & 0.5638 & 0.4113 & 0.5896 & 0.5441 & \second{0.6210} & & \best{0.6868} \\
      & LPIPS $\downarrow$  & & 0.3662 & 0.4468 & 0.3263 & 0.5257 & \second{0.2888} & & \best{0.2454} \\
      & DISTS $\downarrow$  & & 0.2164 & 0.2452 & 0.1960 & 0.2872 & \second{0.1713} & & \best{0.1502} \\
      & CLIP-IQA $\uparrow$ & & 0.3513 & \second{0.5248} & 0.4348 & 0.2646 & \best{0.5690} & & 0.4682 \\
    \midrule
    \multirow[c]{5}{*}{YouHQ40}
      & PSNR $\uparrow$     & \multirow[c]{5}{*}{\shortstack{\textbf{4413}\\(4413 / 0)}} & 22.39 & 19.62 & 23.17 & 22.64 & \second{24.30} & \multirow[c]{5}{*}{\shortstack{\textbf{4235}\\(3445 / 790)}} & \best{25.82} \\
      & SSIM $\uparrow$     & & 0.5895 & 0.4824 & 0.6194 & 0.6323 & \second{0.6740} & & \best{0.7506} \\
      & LPIPS $\downarrow$  & & 0.4091 & 0.4268 & 0.3608 & 0.4600 & \second{0.2997} & & \best{0.2441} \\
      & DISTS $\downarrow$  & & 0.1933 & 0.2012 & 0.1685 & 0.2287 & \second{0.1477} & & \best{0.1155} \\
      & CLIP-IQA $\uparrow$ & & 0.3964 & \best{0.5258} & 0.4657 & 0.2739 & \second{0.4985} & & 0.4277 \\
    \midrule
    \multirow[c]{5}{*}{RealVSR}
      & PSNR $\uparrow$     & \multirow[c]{5}{*}{\shortstack{\textbf{32178}\\(32178 / 0)}} & 22.12 & 20.29 & 22.02 & 17.43 & \second{22.32} & \multirow[c]{5}{*}{\shortstack{\textbf{25759}\\(25331 / 428)}} & \best{22.83} \\
      & SSIM $\uparrow$     & & 0.7163 & 0.5945 & 0.6774 & 0.5215 & \second{0.7301} & & \best{0.7460} \\
      & LPIPS $\downarrow$  & & \second{0.1870} & 0.2671 & 0.2182 & 0.2943 & \best{0.1851} & & 0.1993 \\
      & DISTS $\downarrow$  & & \second{0.0983} & 0.1425 & 0.1169 & 0.1599 & \best{0.0978} & & 0.1017 \\
      & CLIP-IQA $\uparrow$ & & 0.2905 & \second{0.4855} & 0.4510 & 0.3641 & \best{0.5207} & & 0.4666 \\
    \midrule
    \multirow[c]{5}{*}{MVSR4$\times$}
      & PSNR $\uparrow$     & \multirow[c]{5}{*}{\shortstack{\textbf{44854}\\(44854 / 0)}} & 21.80 & 20.42 & \second{22.77} & 22.42 & 22.42 & \multirow[c]{5}{*}{\shortstack{\textbf{36284}\\(35597 / 687)}} & \best{24.29} \\
      & SSIM $\uparrow$     & & 0.7045 & 0.6117 & 0.7418 & 0.7421 & \second{0.7523} & & \best{0.8233} \\
      & LPIPS $\downarrow$  & & 0.4235 & 0.4717 & 0.3568 & 0.4311 & \second{0.3476} & & \best{0.2485} \\
      & DISTS $\downarrow$  & & 0.2498 & 0.2673 & \second{0.2245} & 0.2714 & 0.2363 & & \best{0.1672} \\
      & CLIP-IQA $\uparrow$ & & 0.4118 & \best{0.6106} & 0.3769 & 0.2674 & \second{0.5453} & & 0.4796 \\
    \midrule
    \multirow[c]{5}{*}{MetaSPS}
      & PSNR $\uparrow$     & \multirow[c]{5}{*}{\shortstack{\textbf{185}\\(185 / 0)}} & 25.32 & 23.52 & 25.55 & 23.91 & \second{26.73} & \multirow[c]{5}{*}{\shortstack{\textbf{179}\\(91 / 87)}} & \best{26.83} \\
      & SSIM $\uparrow$     & & 0.8175 & 0.7312 & 0.7959 & 0.7844 & \second{0.8610} & & \best{0.8654} \\
      & LPIPS $\downarrow$  & & 0.2345 & 0.2946 & 0.2415 & 0.2327 & \best{0.1568} & & \second{0.1589} \\
      & DISTS $\downarrow$  & & 0.1301 & 0.1387 & 0.1263 & 0.1067 & \second{0.0915} & & \best{0.0910} \\
      & CLIP-IQA $\uparrow$ & & \second{0.4407} & 0.4329 & \best{0.4958} & 0.3234 & 0.3776 & & 0.3708 \\
    \bottomrule
  \end{tabular*}
  \par\vspace{3pt}
  \parbox{\linewidth}{\scriptsize
    \textit{Note:} Best and second-best metric values are highlighted in \textcolor{red}{red} and \textcolor{blue}{blue}, respectively. Allocation cells report total size on the first line and (video / metadata) on the second, in $10^3$ B. Rates are rounded independently to the nearest integer, so displayed components may differ from their total. No-meta allocations assign zero bytes to metadata. These operating points are not exact matched-rate pairs.
  }\vspace{-5pt}
\end{table*}

We first compare MetaVSR with representative state-of-the-art VSR methods on five public benchmarks, including UDM10~\cite{yi2019pfnl}, SPMCS~\cite{tao2017detail}, YouHQ40~\cite{zhou2024upscale}, RealVSR~\cite{yang2021realvsr}, and MVSR4$\times$~\cite{wang2023mvsr4x}, together with our proposed MetaSPS dataset. All coded sizes reported in Table~\ref{tab:baseline_comparison} are in units of $10^3$ bytes. For MetaSPS, we use the light-noise low-quality setting. The compared baselines include the reconstruction-oriented RealBasicVSR~\cite{chan2022realbasicvsr} and the generative methods Upscale-A-Video~\cite{zhou2024upscale}, MGLD-VSR~\cite{yang2024motion}, STAR~\cite{xie2025star}, and DOVE-5B~\cite{chen2025dove}. Metadata cost is counted, but external methods use released LQ inputs and official checkpoints without common-corpus retraining. This off-the-shelf comparison is not the primary causal evidence for metadata; the controlled 2B experiments below share training and degradation protocols. Accordingly, we ensure that the compressed metadata can be accommodated by the bitrate saved from the compressed low-quality video stream across all evaluated datasets, rather than being treated as free auxiliary information; detailed rate allocations are reported in Appendix Table~\ref{tab:dataset_storage_stats}. We also provide representative qualitative comparisons in Fig.~\ref{fig:visual_comparison}, where MetaVSR produces significantly more accurate object contours and better visual quality than all other baselines on MetaSPS. Additional light-noise and heavy-noise qualitative sweeps under varying LQ compression and Canny edge metadata selection rates are provided in Appendix Figs.~\ref{fig:appendix_vis_ln} and~\ref{fig:appendix_vis_hn}.


Table~\ref{tab:baseline_comparison} shows that MetaVSR achieves strong reconstruction quality across both distortion and perceptual metrics. We defer additional experimental results, implementation notes, and dataset details to the appendix. Compared with DOVE-5B, the most directly related one-step generative VSR baseline, MetaVSR improves PSNR by 1.69~dB on UDM10, 1.52~dB on YouHQ40, 0.51~dB on RealVSR, and 1.87~dB on MVSR4$\times$, while using a smaller 2B backbone. Averaged over the five public datasets, MetaVSR improves PSNR by approximately 1.03~dB and SSIM by 0.055 over DOVE-5B. Although DOVE-5B obtains slightly higher PSNR on SPMCS, MetaVSR still achieves better SSIM, LPIPS, and DISTS, indicating stronger structural and perceptual reconstruction quality. The improvements are particularly consistent on perceptual metrics. MetaVSR reduces LPIPS and DISTS over DOVE-5B on four out of five public datasets, with especially large gains on MVSR4$\times$, where LPIPS decreases from 0.3476 to 0.2485 and DISTS decreases from 0.2363 to 0.1672. These results suggest that the transmitted metadata provides compact but task-relevant structural cues, helping the receiver recover object boundaries, high-frequency details, and perceptually meaningful textures that are difficult to infer from the compressed video stream alone. MetaVSR does not always achieve the highest CLIP-IQA score, which is reasonable because CLIP-IQA is a no-reference metric that may favor visually sharp or semantically plausible generations over faithful reconstruction.

\subsection{Rate--Distortion Evaluation under Matched Total Bitstream Budget}
\label{sec:rd_evaluation}

\begin{figure}[ht]
  \centering
  \hspace*{-4mm}%
  \includegraphics[width=0.98\linewidth]{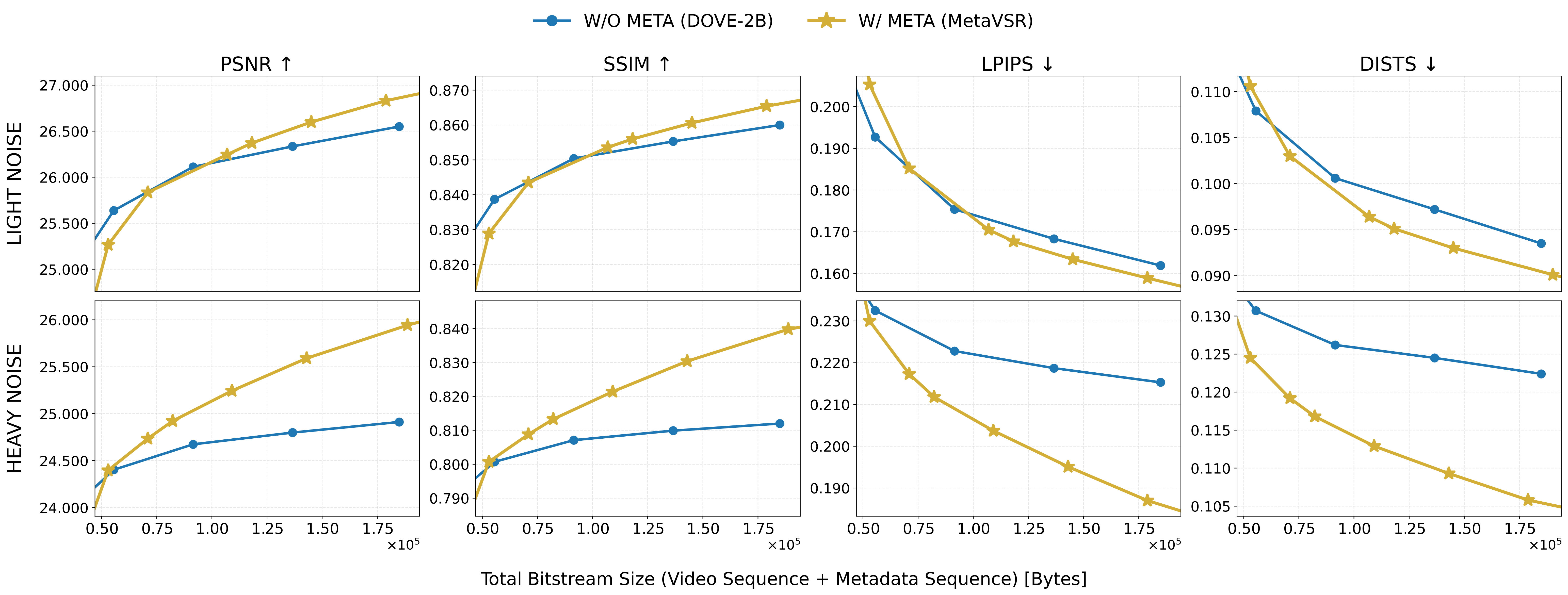}
  \caption{Rate--distortion (R--D) curves under light-noise (LN) and heavy-noise (HN) degradations, showing the effect of Canny edge metadata under matched total transmission budgets.}
  \label{fig:rdo_curves}
\end{figure}

To further evaluate the bitrate efficiency of metadata-guided reconstruction, we conduct a rate--distortion evaluation on MetaSPS under light-noise and heavy-noise degradations. Unlike the fixed-budget comparison, this experiment explicitly varies the total transmission budget and reports complete rate--distortion curves. In Fig.~\ref{fig:rdo_curves}, the horizontal axis denotes the total bitstream size, where the transmitted metadata is included in the overall budget for MetaVSR. We compare two settings: W/O META (DOVE-2B) and W/ META (MetaVSR). W/O META denotes our separately trained DOVE-style CogVideoX-2B no-metadata checkpoint (abbreviated DOVE-2B), while W/ META denotes our MetaVSR model, where compact Canny edge metadata is transmitted together with the compressed video stream. We evaluate PSNR and SSIM for distortion-oriented fidelity, and LPIPS and DISTS for perceptual quality. The two rows in Fig.~\ref{fig:rdo_curves} correspond to the light-noise and heavy-noise degradation settings. In this R--D evaluation, base-video compression is varied within each noise setting to sweep the transmission budget, rather than fixed to the conditioning comparison.

The R--D curves show favorable regions for metadata-assisted reconstruction under both degradation settings. Across most bitrate settings, MetaVSR obtains comparable or higher PSNR/SSIM while reducing LPIPS and DISTS, showing that even when metadata transmission cost is counted, allocating part of the bitrate to compact structural metadata can be more effective than using the entire budget for the video stream alone. The gain becomes more pronounced as degradation increases: in the light-noise setting, MetaVSR reaches a similar PSNR level with approximately $1.4\times10^5$ bytes, compared with nearly $1.8\times10^5$ bytes required by DOVE-2B, corresponding to about 20\% rate saving; under heavy noise, MetaVSR reaches the best PSNR level of DOVE-2B using only about $0.8\times10^5$ bytes, compared with around $1.8\times10^5$ bytes, indicating more than 50\% rate saving. These are approximate equal-quality savings read from the evaluated curves, rather than BD-rate estimates. The allocation benefit depends on the total budget and degradation; metadata is not beneficial at every operating point. Repeating the allocation study with only the base codec changed gives approximately 18\% total-rate saving with HEVC/H.265 and 16\% with VVC/H.266 at matched PSNR; metadata remains JBIG2-coded. Appendix Fig.~\ref{fig:appendix_codec_rd} reports the R--D curves for H.264, HEVC/H.265, and VVC/H.266 under both LN and HN. A separate direct-HR VVC reference is reported in Appendix~\ref{sec:direct_hr}.

\subsection{Ablation Study on Edge Selection}

\noindent\textbf{Selection policy.} To test whether prioritizing high-mismatch regions is effective, we compare forward, reverse, and random patch selection with the LQ video fixed as uncompressed. The forward policy selects patches with the largest LQ--HR mismatch (Sec.~\ref{sec:canny_select}), the reverse policy selects the lowest-mismatch patches first, and the random policy samples patches uniformly. We use identical selection ratios and plot PSNR, SSIM, LPIPS, and DISTS against the measured metadata sizes in Fig.~\ref{fig:edge_selection_ablation}. Forward selection generally performs best; random selection lies between forward and reverse on PSNR, LPIPS, and DISTS, with SSIM an exception. This comparison supports the tested mismatch-guided policy, rather than establishing its optimality.

\medskip
\noindent\begin{minipage}{\linewidth}
  \centering
  \includegraphics[width=0.95\linewidth]{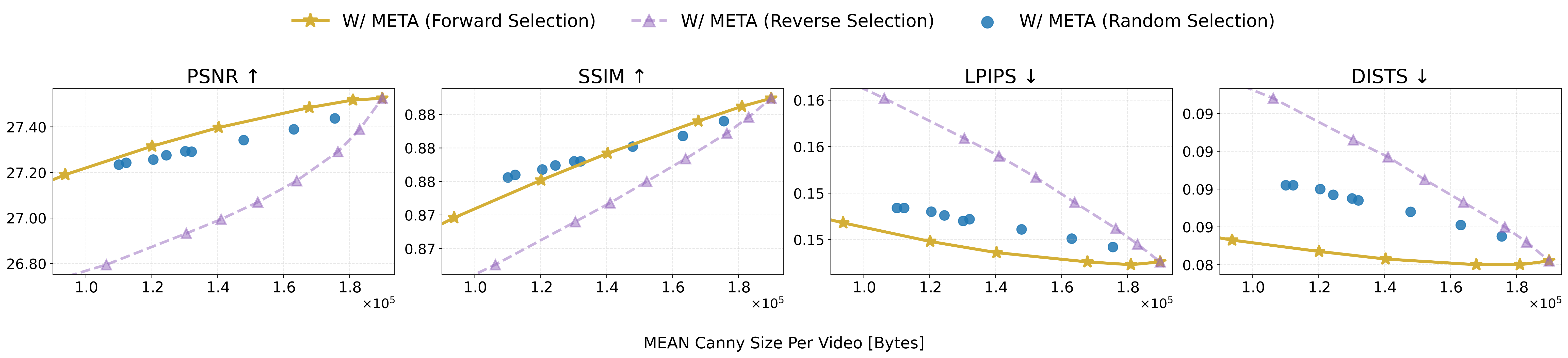}
  \captionof{figure}{Forward, random, and reverse edge selection with fixed uncompressed LQ video, plotted against measured metadata sizes.}
  \label{fig:edge_selection_ablation}
\end{minipage}

\medskip
\noindent\textbf{Sparse versus full-map metadata.} To test whether the metadata budget is better spent on selected local edges than a rate-controlled full-frame edge map, we fix the base video and approximately match JBIG2-coded metadata sizes, with a maximum size mismatch of approximately 3.3\% across the tested pairs. The full-map baseline uses Gaussian pre-smoothing before Canny extraction instead of mismatch-guided patch selection. Figure~\ref{fig:sparse_dense} shows that sparse selection improves all four metrics at the tested points: at 1\%--10\% selection, PSNR increases by 0.18--0.33 dB, SSIM by 0.0061--0.0111, and LPIPS/DISTS decrease by 0.0294--0.0427/0.0179--0.0250. At 20\%, the PSNR difference is only 0.01 dB and does not establish statistically significant superiority. Pre-smoothing changes structural content as well as coded size, so these results support sparse selection against this specific full-map baseline, not every dense representation.

\medskip
\noindent\begin{minipage}{\linewidth}
  \centering
  \includegraphics[width=0.98\linewidth]{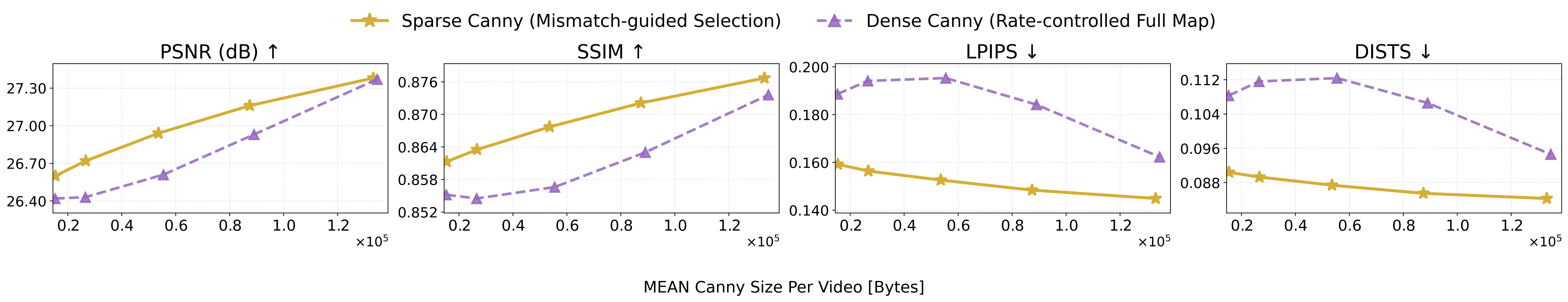}
  \captionof{figure}{Sparse versus rate-controlled full-map Canny on a fixed base stream with approximately matched metadata sizes.}
  \label{fig:sparse_dense}
\end{minipage}

\subsection{Controlled Conditioning Comparison}
\label{sec:controlled_conditioning}

To compare different conditioning mechanisms, we evaluate receivers using the same LQ inputs and full Canny edge maps at two specific operating points, defined as follows:
\begin{center}
\small
\setlength{\tabcolsep}{6pt}
\renewcommand{\arraystretch}{1.0}
\resizebox{0.75\linewidth}{!}{%
\begin{tabular}{lcccc}
\toprule
Setting & Gaussian noise $\sigma$ & Gaussian blur $(k,\sigma)$ & Video stream & Metadata stream \\
\midrule
Light degradation (LD) & 10 & $(5,0.8)$ & No compression & Full Canny edge map \\
Heavy degradation (HD) & 20 & $(7,1.2)$ & H.264, $\approx10\%$ original size & Full Canny edge map \\
\bottomrule
\end{tabular}
}
\end{center}

Within each setting, all receivers use the same LQ input, and all metadata-conditioned variants receive the same full Canny edge map. All variants in Table~\ref{tab:conditioning_ablation} use the same 2B initialization, training data, degradation pipeline, two-stage objectives, optimization schedule, and evaluation protocol. Cross-attention uses shared encoder/projection inputs and one-way rather than bidirectional joint attention. The T2I-Adapter-style branch has four factorized 3D residual blocks; the ControlNet-style implementation copies the first eight CogVideoX blocks and uses zero-convolution residual injection. Native fusion performs best among these tested implementations, gaining 0.98 dB PSNR under LD and 2.14 dB under HD over no-metadata DOVE-2B. Branch capacity and injection depth differ, so this is not a strictly parameter- or compute-matched comparison; counts and measured receiver timing are in Appendix~\ref{sec:receiver_provenance}.

\begin{table}[t]
  \centering
  \begin{minipage}[t]{0.605\linewidth}
    \vspace{0pt}
    \begin{minipage}[t][3.8em][t]{\linewidth}
      \caption{Conditioning comparison on MetaSPS. All conditioned variants use full Canny input.}
      \label{tab:conditioning_ablation}
    \end{minipage}
    \centering
    \scriptsize
    \setlength{\tabcolsep}{4pt}
    \renewcommand{\arraystretch}{1.1}
    \resizebox{\linewidth}{!}{%
    \begin{tabular}{lcc}
      \toprule
      \multirow[c]{2}{*}{Receiver} & Light degradation (LD) & Heavy degradation (HD) \\
      \cmidrule(lr){2-3}
      & \multicolumn{2}{c}{PSNR $\uparrow$ / SSIM $\uparrow$ / LPIPS $\downarrow$ / DISTS $\downarrow$} \\
      \specialrule{0.11em}{2.5pt}{2.5pt}
      DOVE-2B (no metadata) & 26.55 / 0.8600 / 0.1619 / 0.0935 & 22.78 / 0.7552 / 0.2962 / 0.1558 \\
      Cross-attention & 26.52 / 0.8563 / 0.1659 / 0.0922 & 22.96 / 0.7588 / 0.2891 / 0.1472 \\
      T2I-Adapter & 26.64 / 0.8641 / 0.1526 / 0.0869 & 22.92 / 0.7622 / 0.2793 / 0.1435 \\
      ControlNet & 26.79 / 0.8659 / 0.1656 / 0.1003 & 23.55 / 0.7848 / 0.2721 / 0.1590 \\
      MetaVSR (Ours) & 27.53 / 0.8813 / 0.1426 / 0.0842 & 24.92 / 0.8240 / 0.2168 / 0.1179 \\
      \bottomrule
    \end{tabular}%
    }
  \end{minipage}
  \hfill
  \begin{minipage}[t]{0.38\linewidth}
    \vspace{0pt}
    \begin{minipage}[t][3em][t]{\linewidth}
      \caption{Metadata-robustness comparison on MetaSPS.}
      \label{tab:metadata_robustness}
    \end{minipage}
    \centering
    \scriptsize
    \setlength{\tabcolsep}{4pt}
    \renewcommand{\arraystretch}{1.06}
    \resizebox{\linewidth}{!}{%
    \begin{tabular}{lc}
      \toprule
      \multirow[c]{2}{*}{Condition} & Light degradation (LD) \\
      \cmidrule(lr){2-2}
      & PSNR $\uparrow$ / SSIM $\uparrow$ / LPIPS $\downarrow$ / DISTS $\downarrow$ \\
      \specialrule{0.11em}{2.5pt}{2.5pt}
      DOVE-2B (no metadata) & 26.55 / 0.8600 / 0.1619 / 0.0935 \\
      Clean metadata & 27.53 / 0.8813 / 0.1426 / 0.0842 \\
      BAC (mild) & 27.44 / 0.8767 / 0.1467 / 0.0866 \\
      BAC (severe) & 27.38 / 0.8756 / 0.1471 / 0.0858 \\
      Shift (2 pixels) & 27.28 / 0.8747 / 0.1476 / 0.0870 \\
      Shift (4 pixels) & 27.26 / 0.8741 / 0.1483 / 0.0872 \\
      Random patch loss (20\%) & 27.44 / 0.8795 / 0.1442 / 0.0855 \\
      Random patch loss (50\%) & 27.29 / 0.8765 / 0.1470 / 0.0875 \\
      \bottomrule
    \end{tabular}%
    }
  \end{minipage}\vspace{-6pt}
\end{table}

\subsection{Robustness to Imperfect Metadata}

To assess sensitivity to imperfect guidance, we perturb decoded metadata at inference under the LD operating point defined in Sec.~\ref{sec:controlled_conditioning}. The sender has clean HR video and transmits its extracted edges with the LQ stream; extracting guidance from already degraded LQ video is outside this setting. Table~\ref{tab:metadata_robustness} tests binary asymmetric channel (BAC) corruption, shifts of the full edge clip by 2 or 4 pixels in a random direction, and random loss of 20\%/50\% of the edge-selection-grid patches. Each patch-loss rate is averaged over five independent masks; patches are discarded randomly rather than by mismatch score. BAC independently flips each decoded edge-map pixel: $p_{0\to1}$ is the false-edge insertion probability and $p_{1\to0}$ is the true-edge deletion probability. Mild/severe settings use $(p_{0\to1},p_{1\to0})=(0.001,0.05)$ and $(0.005,0.20)$, respectively; this tests decoded-map corruption rather than errors in the JBIG2 or video bitstream.

All tested perturbations outperform our no-metadata DOVE-2B receiver on all four metrics. A 4-pixel shift retains gains of 0.71 dB PSNR and 0.0141 SSIM, with LPIPS/DISTS lower by 0.0136/0.0063. From the unrounded five-mask means, increasing patch loss from 20\% to 50\% reduces PSNR/SSIM by 0.1446 dB/0.0030 and increases LPIPS/DISTS by 0.0028/0.0020. At 50\% loss, the gains over DOVE-2B remain 0.74 dB PSNR and 0.0165 SSIM, with LPIPS/DISTS lower by 0.0149/0.0060. These tests cover binary corruption, spatial misalignment, and random patch loss, not temporal misalignment, burst loss, retransmission, or protocol overhead.


\section{Conclusions}
\label{sec:conclusions}

We presented MetaVSR, a budgeted sender--receiver generative VSR framework examining whether a fixed transmission budget should go entirely to the compressed base stream or partly to compact structural metadata. MetaVSR encodes low-quality video and decoded metadata through the native 3D VAE and fuses them in the original DiT attention blocks, using sender-side edge metadata as a lightweight uncertainty-reduction signal. Rate--distortion experiments show that, with metadata cost explicitly counted, compact structural side information can improve reconstruction quality and bitrate efficiency over receiver-only generative VSR, especially under stronger degradation.

\paragraph{Scope and limitations.}
Validation is limited to Canny edges and the DOVE/CogVideoX family. Other modalities and backbones require adaptation; MetaVSR-5B, 4K reconstruction, and end-to-end commercial or real-time deployment were not evaluated. Sparse selection is supported only against the tested dense baseline, and metadata is not beneficial at every budget. Same-protocol learned-codec integrations were not compared.

\paragraph{Fallback and deployment.}
The base stream remains independently decodable, and MetaVSR can still operate without metadata by using an all-zero edge map. Under the LD conditioning setting, it achieves PSNR/SSIM/LPIPS/DISTS of 26.76/0.8644/0.1577/0.0920, comparable to 26.55/0.8600/0.1619/0.0935 for our separately trained no-metadata 2B receiver. The small differences reflect variation across training runs and checkpoints.Therefore, when metadata is unavailable, MetaVSR can simply use an all-zero edge map. For 9-frame 720p batch-1 FP16 inference on an A100-SXM4-80GB, MetaVSR takes 14.78 s/clip versus 10.78 s for DOVE-2B (about 37\% overhead); both use 30.8 GB peak memory. These receiver timings exclude end-to-end deployment latency. Future work will explore model compression techniques, including quantization, knowledge distillation, and model pruning, to reduce deployment cost.

\newpage
\section*{Funding}

This work was supported by research funding from TCL.

\section*{Competing Interests}

Other than the funding disclosed above and the affiliations listed in the author information, the authors declare no additional competing financial interests during the 36 months prior to submission.

{\small

}

\appendix

\newpage

\section{Additional Implementation and Compute Details}
\label{sec:compute_details}

\paragraph{Compute resources.}
All experiments were implemented in PyTorch and conducted on four NVIDIA A100 GPUs. Model fine-tuning used fp16 mixed precision, DeepSpeed ZeRO-2, and gradient checkpointing, with per-GPU batch size 1 and gradient accumulation 1 for an effective batch size of 4. Evaluation was conducted on the same GPU platform. The main hardware and runtime settings are summarized below for reproducibility.

\begin{itemize}
  \item GPU memory: 80GB A100
  \item GPU configuration: 4 $\times$ NVIDIA A100, per-GPU batch $=1$, gradient accumulation $=1$, effective batch $=4$
  \item Mixed precision / distributed training: fp16 with DeepSpeed ZeRO-2
  \item Training time for MetaVSR: ~4 days
  \item Metadata extraction time: $\approx$\,6\,s/clip ($32$f, $1280{\times}720$, CPU); edge extraction + JBIG2 compression.
\end{itemize}

\paragraph{Training and evaluation details.}
We summarize the main training and evaluation settings used for MetaVSR and the no-metadata baseline, including backbone, optimization, input configuration, degradation pipeline, evaluation metrics, and the dataset/checkpoint conventions used in Table~\ref{tab:baseline_comparison}.

\begin{itemize}
  \item Backbone: CogVideoX-2B fine-tuned in two stages (Stage 1 pre-training + Stage 2 supervised fine-tuning (SFT))
  \item Optimizer: AdamW ($\beta_1=0.9$, $\beta_2=0.95$, $\epsilon=10^{-8}$)
  \item Learning rate: Stage 1 uses $2\times10^{-5}$; Stage 2 uses $5\times10^{-6}$
  \item Batch size: per-GPU batch $=1$, gradient accumulation $=1$, effective batch $=4$
  \item Training steps / epochs: Stage 1 runs for 7{,}500 steps and Stage 2 runs for 1{,}000 steps;
  \item Weight decay: $10^{-4}$
  \item Gradient clip: max grad norm $=0.1$
  \item Scheduler: \texttt{constant\_with\_warmup} with 100 linear warmup steps
  \item Input frames: Stage 1 uses 25 frames at $320\times640$ and 17 frames at $720\times1280$, following the resolution schedule below; Stage 2 uses 2 frames
  \item Resolution during training: Stage 1 video schedule is $25\times320\times640 \rightarrow 17\times720\times1280$ at steps 0 / 5000; Stage 2 uses video resolution $2\times320\times640$ and image resolution $1\times320\times640$ with \texttt{image\_ratio}$=0.8$
  \item The 25-frame $320\times640$ and 17-frame $720\times1280$ settings are separate training configurations; fewer frames at higher spatial resolution fit the GPU memory/activation budget. LQ and HR clips have identical frame counts, with no temporal subsampling or interpolation.
  \item Canny edge detector parameters: thresholds 50/150 with Gaussian kernel $5 \times 5$ and $\sigma=1.4$
  \item Training-time data augmentation pipeline: Real-ESRGAN-style~\cite{wang2021real} pipeline defined in \texttt{configs/degradation\_image\_video.yaml} (random blur + resize + Gaussian/Poisson noise + JPEG + MPEG, followed by a second-order degradation with sinc filtering)
  \item MetaSPS evaluation degradation purpose: simulate realistic ``capture-side'' degradation layered atop bitrate-controlled compression artifacts.
  \item MetaSPS light-noise / heavy-noise settings: per-pixel grayscale Gaussian additive noise with $\sigma \in \{10, 20\}$ for LN / HN, respectively, clipped to the valid dynamic range; separable Gaussian blur (``ISO blur'') with $(k, \sigma) = (5, 0.8)$ for LN and $(7, 1.2)$ for HN, where $k$ is the kernel size in pixels.
  \item Metrics implementation: PSNR, SSIM, LPIPS, DISTS, CLIP-IQA
\end{itemize}

\section{Backbone Adaptation}
\label{sec:appendix_backbone_adaptation}

For completeness, we summarize the DOVE-style backbone adaptation~\cite{chen2025dove} objective used to fine-tune the CogVideoX receiver. In the first stage, the high-resolution target $x_{\mathrm{hr}}$ is encoded into the latent space as $z_{\mathrm{hr}}=\mathcal{E}(x_{\mathrm{hr}})$. The denoised latent $z_{\mathrm{sr}}$ from Eq.~\eqref{eq:onestep_vpred} is optimized to match the target latent by minimizing a normalized latent reconstruction loss:
\begin{equation}
\mathcal{L}_{\mathrm{s1}}
= \frac{1}{\|z_{\mathrm{hr}}\|_2^2}\,\big\|z_{\mathrm{sr}}-z_{\mathrm{hr}}\big\|_2^2.
\label{eq:stage1_latent}
\end{equation}
During this stage, the VAE remains frozen, and only the DiT denoiser is updated.

In the second stage, we further optimize the model in the pixel domain to improve visual fidelity and recover fine-scale details. For image samples, the pixel-space objective is defined as
\begin{equation}
\mathcal{L}_{\mathrm{s2,img}}
= \|\hat{x}_{\mathrm{sr}} - \hat{x}_{\mathrm{hr}}\|_2^2
+ \lambda_{1}\,\mathcal{L}_{\mathrm{per}}(\hat{x}_{\mathrm{sr}},\hat{x}_{\mathrm{hr}}),
\label{eq:stage2_img}
\end{equation}
Here $\hat{x}_{\mathrm{sr}}$ and $\hat{x}_{\mathrm{hr}}$ denote single-frame reconstructed and target images; unhatted $x_{\mathrm{sr}},x_{\mathrm{hr}}$ below denote video sequences. $\mathcal{L}_{\mathrm{per}}$ is perceptual loss, and $\lambda_1,\lambda_2$ are its and the temporal loss's weights. $n$ is the number of video frames, $i$ their index, and $\Delta$ the adjacent-frame difference. For video sequences, we additionally impose a temporal consistency term based on frame differences:
\begin{align}
\mathcal{L}_{\mathrm{s2,vid}}
&= \|x_{\mathrm{sr}} - x_{\mathrm{hr}}\|_2^2
+ \lambda_{1}\,\mathcal{L}_{\mathrm{per}}(x_{\mathrm{sr}},x_{\mathrm{hr}})
+ \lambda_{2}\,\mathcal{L}_{\mathrm{frame}}(x_{\mathrm{sr}},x_{\mathrm{hr}}), \label{eq:stage2_vid} \\
\mathcal{L}_{\mathrm{frame}}
&= \frac{1}{n-1}\sum_{i=2}^{n}
\bigl\|\Delta x^{(i)}_{\mathrm{sr}} - \Delta x^{(i)}_{\mathrm{hr}}\bigr\|_{1},
\quad
\Delta x^{(i)} = x^{(i)} - x^{(i-1)}.
\label{eq:frame_diff}
\end{align}

\section{Additional Visual Results}
\label{sec:AD_Visual_Results}

\subsection{Visual Illustration of Reconstruction Quality}

\begin{figure*}[!htbp]
  \centering
  \includegraphics[width=0.98\textwidth]{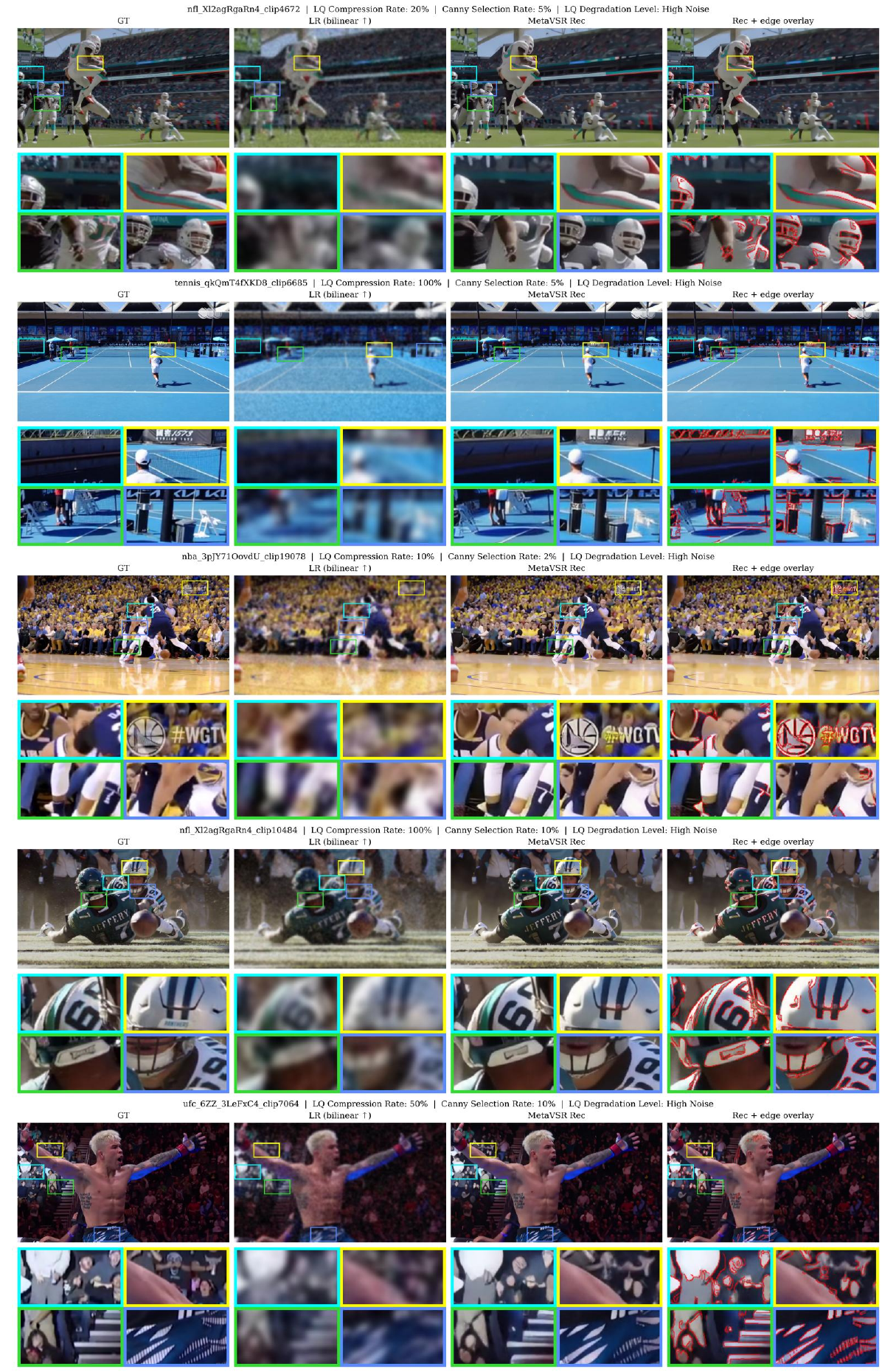}
  \caption{Additional MetaVSR qualitative results on MetaSPS under the heavy-noise setting. The examples cover different LQ compression rates and Canny edge metadata selection rates.}
  \label{fig:appendix_vis_hn}
\end{figure*}

\begin{figure*}[!htbp]
  \centering
  \includegraphics[width=0.98\textwidth]{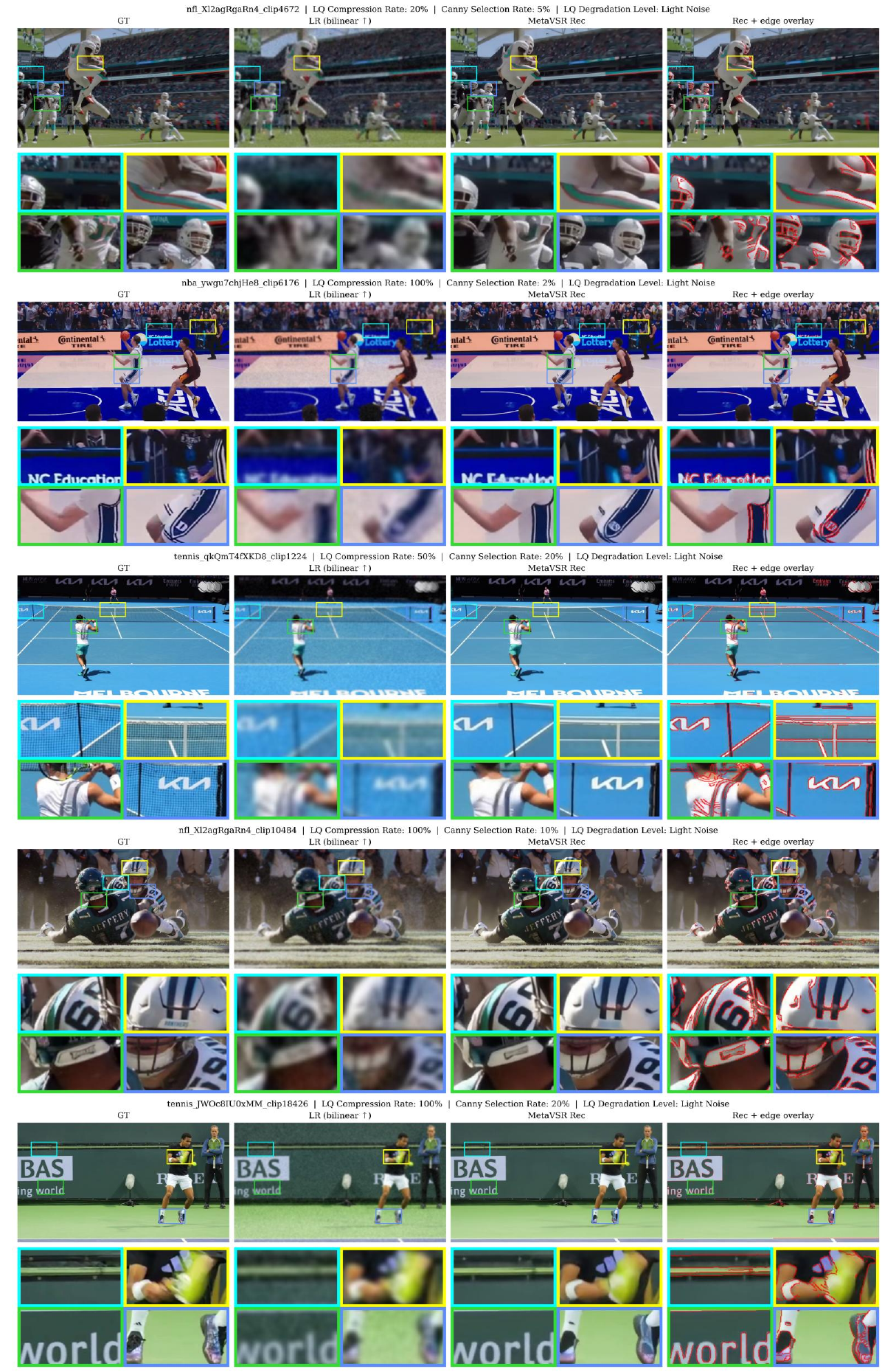}
  \caption{Additional MetaVSR qualitative results on MetaSPS under the light-noise setting. The examples cover different LQ compression rates and Canny edge metadata selection rates.}
  \label{fig:appendix_vis_ln}
\end{figure*}

We complement quantitative benchmarks with qualitative visualizations that isolate two tightly coupled controls in our pipeline: the bitrate of the low-quality video stream and the Canny edge metadata supplied alongside it. Figures~\ref{fig:appendix_vis_hn} and~\ref{fig:appendix_vis_ln} provide additional examples under heavy-noise and light-noise settings, respectively, covering different sports categories, LQ compression rates, and Canny edge metadata selection rates.

For consistency, all examples follow the same visualization format. Each subfigure is organized as a $2 \times 4$ grid. The top row shows the ground-truth frame, the bilinearly upsampled LQ input, the MetaVSR reconstruction, and the reconstruction with the transmitted Canny edge map overlaid in red. The bottom row provides a $2 \times 2$ zoom-in mosaic of four non-overlapping $90 \times 160$ px crops selected from dense edge regions. Within each subfigure, the same frame index and crop coordinates are reused across all compared views, enabling direct pixel-level inspection of structural fidelity, boundary sharpness, and metadata-guided restoration behavior.

\FloatBarrier

\FloatBarrier

\section{Supplementary Materials for Baseline Comparison}

To clarify the experimental protocol used for the results in Table~\ref{tab:baseline_comparison}, we emphasize the following setup choices:\\

\noindent 1. For all public datasets used in Table~\ref{tab:baseline_comparison}, external receiver-only methods use the \textbf{released default LQ inputs}; MetaVSR uses the budgeted compressed stream plus coded metadata.\\
\noindent 2. For all baseline methods in Table~\ref{tab:baseline_comparison}, external baseline results use \textbf{official public VSR checkpoints} without additional training. Our controlled DOVE-style 2B no-metadata checkpoint is separately trained, as distinguished in Table~\ref{tab:model_provenance}.

\subsection{Sender-Side Bitrate Statistics}
\label{sec:appendix_bitrate_stats}

Table~\ref{tab:dataset_storage_stats} summarizes the sender-side bitrate allocation under a shared transmission budget. Here, $R_{\mathrm{ori}}$ denotes the original low-quality video size, $R_{\mathrm{ori}}-R_{\mathrm{video}}$ denotes the bitrate saved by compressing the base stream, $R_{\mathrm{meta}}$ denotes the transmitted metadata size, and $R_{\mathrm{total}} / R_{\mathrm{ori}}$ reports the normalized total transmitted size after including both compressed video and metadata. Across all evaluated datasets, the transmitted metadata remains within the bitrate saved from the compressed base stream, confirming that the metadata channel is explicitly budgeted rather than treated as free auxiliary information.

\begin{center}
  \scriptsize
  \setlength{\tabcolsep}{3.4pt}
  \renewcommand{\arraystretch}{1.00}
  \captionsetup{hypcap=false}
  \captionof{table}{Sender-side bitrate statistics for the compressed base stream and transmitted metadata under a shared transmission budget.}
  \label{tab:dataset_storage_stats}
  \begin{tabular}{>{\raggedright\arraybackslash}m{3.0cm}|>{\centering\arraybackslash}m{1.5cm}>{\centering\arraybackslash}m{1.5cm}>{\centering\arraybackslash}m{1.5cm}>{\centering\arraybackslash}m{1.5cm}>{\centering\arraybackslash}m{1.5cm}>{\centering\arraybackslash}m{1.5cm}}
    \toprule
    \shortstack[l]{Dataset} & UDM10 & YouHQ40 & SPMCS & RealVSR & MVSR4$\times$ & MetaSPS \\
    \specialrule{0.11em}{2.5pt}{2.5pt}
    Original Size, $R_{\mathrm{ori}}$  (B) & 2,687,136 & 4,412,644 & 1,470,328 & 32,178,207 & 44,854,070 & 184,909 \\
    $R_{\mathrm{ori}}-R_{\mathrm{video}}$  (B) & 590,374 & 967,464 & 323,517 & 6,846,888 & 9,257,346 & 93,422 \\
    \shortstack[l]{$R_{\mathrm{meta}}$} (B) & 141,595 & 789,513 & 229,816 & 428,031 & 687,286 & 87,423 \\
    \shortstack[l]{$R_{\mathrm{total}}$ / $R_{\mathrm{ori}}$} (\%) & 83.3\% & 96.0\% & 93.6\% & 80.1\% & 80.9\% & 96.8\% \\
    \bottomrule
  \end{tabular}
\end{center}

\subsection{Rate--Distortion Curves across Base-Video Codecs}
\label{sec:appendix_codec_rd}

\begin{figure}[!htbp]
  \centering
  \includegraphics[width=0.98\linewidth]{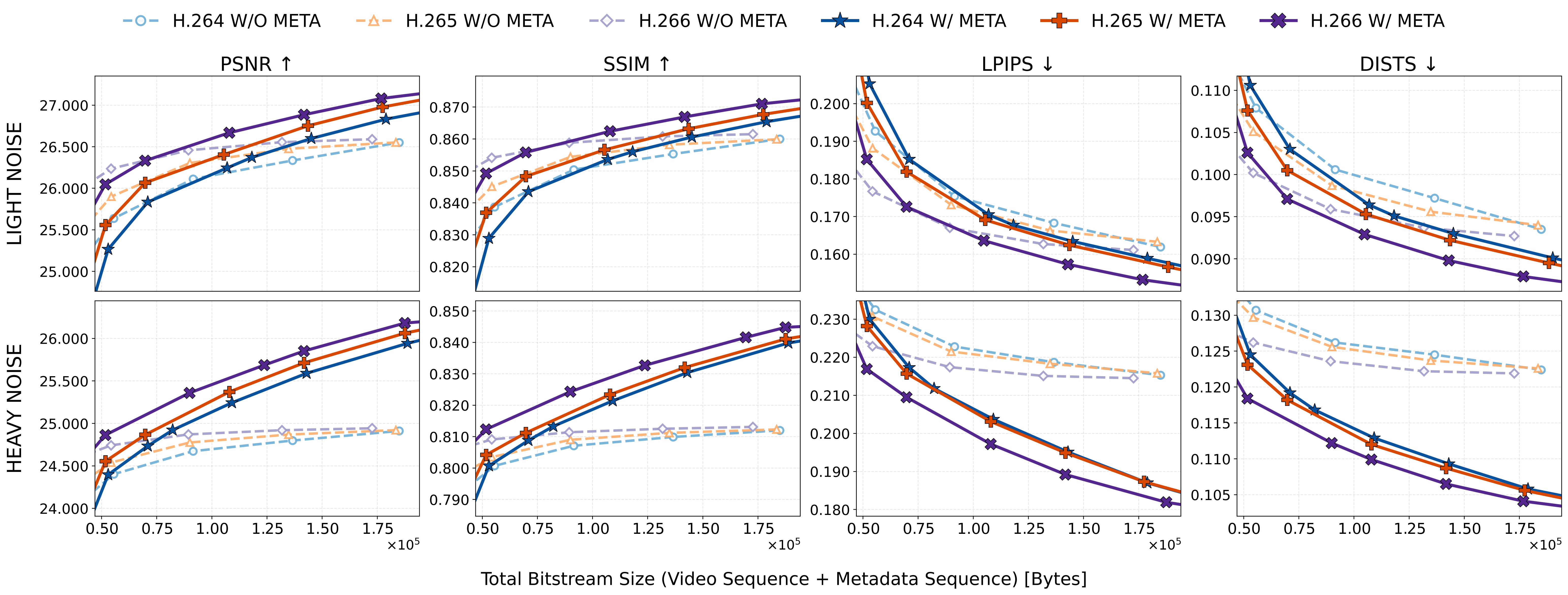}
  \caption{R--D curves on MetaSPS with H.264, HEVC/H.265, and VVC/H.266 base-video coding. Top: light-noise (LN); bottom: heavy-noise (HN). Columns report PSNR, SSIM, LPIPS, and DISTS. Dashed curves use the no-metadata DOVE-2B receiver; solid curves use MetaVSR with JBIG2-coded Canny metadata. The horizontal axis reports total transmitted size in bytes, including metadata where present.}
  \label{fig:appendix_codec_rd}
\end{figure}

To assess whether the metadata-allocation benefit is specific to H.264, Fig.~\ref{fig:appendix_codec_rd} compares H.264, HEVC/H.265, and VVC/H.266 on MetaSPS under LN and HN. Only the base-video codec changes; the receiver models, test sequences, degradation settings, edge-selection procedure, and JBIG2 metadata coding remain unchanged. For each codec, W/O META denotes our no-metadata DOVE-2B receiver and W/ META denotes MetaVSR. The horizontal axis includes both video and metadata bytes for MetaVSR. At matched PSNR, the reported total-rate savings are approximately 18\% with HEVC/H.265 and 16\% with VVC/H.266. Thus allocating part of the shared budget to Canny metadata remains beneficial with these stronger base codecs and is not specific to H.264. The benefit remains budget-dependent, rather than a uniform improvement at every operating point; these summaries are not BD-rate estimates.

\FloatBarrier

\section{Receiver Provenance and Conditioning Capacity}
\label{sec:receiver_provenance}

The official DOVE-5B and our separately trained no-metadata 2B receiver are different checkpoints (Table~\ref{tab:model_provenance}). The latter and MetaVSR use the same CogVideoX-2B initialization and DOVE-style VSR adaptation. MetaVSR-5B was not trained; no scaling claim is made. 

\begin{table}[!htbp]
  \centering
  \scriptsize
  \setlength{\tabcolsep}{4pt}
  \renewcommand{\arraystretch}{1.2}
  \caption{Distinct model origins and experimental roles. Both controlled 2B models are VSR-adapted, not unadapted text-to-video checkpoints.}
  \label{tab:model_provenance}
  \begin{tabular}{p{2.8cm}|p{2.0cm}|p{3.7cm}|p{3.9cm}}
    \toprule
    Model & Initialization & Adaptation / metadata & Experimental role \\
    \specialrule{0.11em}{2.5pt}{2.5pt}
    Official DOVE-5B & CogVideoX1.5-5B & Original two-stage DOVE VSR; no metadata & External official checkpoint in Table~\ref{tab:baseline_comparison} \\
    Our no-metadata DOVE-2B & CogVideoX-2B & Author-trained DOVE-style VSR; no metadata & Controlled 2B receiver for ablation and R--D \\
    MetaVSR-2B & CogVideoX-2B & Same VSR framework plus edge conditioning & Proposed metadata-assisted receiver \\
    \bottomrule
  \end{tabular}
\end{table}

\FloatBarrier

\noindent\textbf{Conditioning capacity.} T2I-Adapter and ControlNet freeze the 1.694B-parameter DOVE-2B backbone and train only their conditioning branches, with 7.394M and 487.5M trainable parameters, respectively. The frozen backbone remains active during inference, giving approximately 1.701B and 2.182B inference-active parameters. MetaVSR fine-tunes approximately 1.694B parameters and has the same inference-active count, without a separate control branch. Cross-attention adds less than 0.001B projection parameters at the reported precision. The comparison is not capacity-matched because trainable capacity, injection depth, and implementation differ; nevertheless, MetaVSR does not have the largest inference-active model, since ControlNet is larger.

\noindent\textbf{Measured receiver cost.} With 9-frame 720p clips, batch size 1, FP16, and one-step inference on an A100-SXM4-80GB, DOVE-2B and MetaVSR require 10.78 and 14.78 s/clip, respectively, with 30.8 GB peak memory for both. The longer metadata-conditioned token sequence adds approximately 37\% latency. Cross-attention, T2I-Adapter, and ControlNet were not profiled under this runtime setting, so no latency comparison is made for those variants.

\section{MetaSPS Benchmark Role}
\label{sec:metasps_role}

MetaSPS is a targeted benchmark for asking whether sender-derived structural guidance remains useful after compression and whether its coded cost is justified under a shared video--metadata transmission budget. It complements conventional VSR benchmarks, which primarily evaluate reconstruction from paired HR/LQ videos, by providing aligned structural streams and controlled base-video compression, metadata selection, and coding. Its contribution is this evaluation setting and extraction/alignment pipeline, rather than dataset scale or a claim that no related benchmark exists.

Sports clips are suitable for this stress test because they combine rapid motion with small balls, object boundaries, field markings, scoreboard text, and dense crowd texture. MetaSPS contains 49 clips spanning basketball, American football, tennis, and combat sports, enabling evaluation of structural preservation and video--metadata budget allocation in these scenarios. We do not claim that MetaSPS is universally harder than other VSR datasets; equal normalized file-size reductions do not imply equal QP or distortion, and rate sensitivity depends on content.

The benchmark provides aligned Canny edges, depth, 2D skeletons, 3D poses, and ROI contours. Only Canny edges are experimentally validated in this work. The remaining streams are resources for future metadata-guided restoration studies, not evidence that the current checkpoint generalizes to other modalities.

\section{Direct-HR VVC Reference}
\label{sec:direct_hr}

This single low-rate reference changes the transmitted resolution and should not be conflated with the noisy LQ-based allocation experiments. Direct-HR coding preserves high-frequency information at sufficiently high rates; its unmeasured crossover is not claimed here. MetaVSR also retains an independently decodable LQ base stream. Same-protocol learned ultra-low-bitrate codecs have not been integrated.

\begin{table}[!htbp]
  \centering
  \scriptsize
  \setlength{\tabcolsep}{4pt}
  \renewcommand{\arraystretch}{1.05}
  \caption{Illustrative direct-HR VVC comparison on the same clip, without added transmission noise. MetaVSR size includes video and metadata. No full-range superiority is claimed.}
  \label{tab:direct_hr_vvc}
  \begin{tabular}{lrrrrr}
    \toprule
    System & Total (B) & PSNR $\uparrow$ & SSIM $\uparrow$ & LPIPS $\downarrow$ & DISTS $\downarrow$ \\
    \specialrule{0.11em}{2.5pt}{2.5pt}
    Direct-HR VVC & 14,967 & 23.6 & 0.78 & 0.32 & 0.16 \\
    LQ+VSR (MetaVSR) & 14,922 & 24.3 & 0.81 & 0.26 & 0.14 \\
    \bottomrule
  \end{tabular}
\end{table}

\FloatBarrier


\section{Dataset Detail \& Metadata Extraction}
\label{sec:metadata-extraction}

\paragraph{Dataset release, provenance, and access.}
MetaSPS is constructed from publicly available YouTube sports videos uploaded
by official sports-media channels, covering basketball, American football,
tennis, and combat-sports content. For each clip, we maintain a source
manifest containing the YouTube video ID, source channel, clip start/end
time, selected frame indices, frame rate, resolution, split assignment, and
all preprocessing parameters/code needed to reproduce the benchmark from legally
accessible source videos.

The full MetaSPS benchmark was not publicly released during review. For the
review stage, we provide representative MetaSPS samples, aligned metadata
examples, and the metadata extraction pipeline in anonymized supplementary
material. The planned release includes the metadata extraction
pipeline, benchmark construction protocol, benchmark manifest, evaluation
code, and derived metadata where permitted, together with documentation,
license information, and persistent hosting. We will also release sample
clips for which redistribution rights have been verified. For source videos
whose redistribution is restricted, we will instead provide clip
identifiers and reconstruction instructions consistent with the original
license terms.

Because the source videos are hosted on YouTube and may be subject to
source-license and platform restrictions, we do not generally redistribute
raw RGB videos, decoded RGB frames, or processed RGB clip tensors,
including \texttt{.mp4}, \texttt{.mkv}, \texttt{.png}, or RGB
\texttt{.npy} versions of the clips, except for sample clips with verified
redistribution rights. For the remaining sources, the released code,
manifest, and reconstruction instructions are designed to reproduce the
benchmark from legally obtained local copies of the source videos. The
released metadata and code are intended for non-commercial research on
metadata-guided video super-resolution, bitrate-aware video restoration,
and aligned conditioning-signal evaluation. MetaSPS is not intended for
commercial rebroadcasting, identity recognition, athlete surveillance, or
misleading media manipulation.

\subsection{Dataset Composition}

We curate a 49-clip benchmark of action-rich sports footage spanning four
categories: basketball (NBA), American football (NFL), tennis, and combat
sports (UFC). The per-category clip counts are 15, 10,
12, and 12, respectively. Every clip is a 32-frame segment recorded at
$1280 \times 720$ pixels and 8 frames per second, encoded with H.264 and
distributed in both Matroska (\texttt{.mkv}) and MPEG-4 (\texttt{.mp4})
containers as redundant copies. The dataset therefore contains
$49 \times 32 = 1{,}568$ unique frames in total. For metadata extraction the
videos are decoded once into per-clip directories of lossless 24-bit PNGs; these PNGs are the
canonical RGB inputs every extractor reads.

\begin{figure*}[!htbp]
  \centering
  \includegraphics[width=0.9\textwidth]{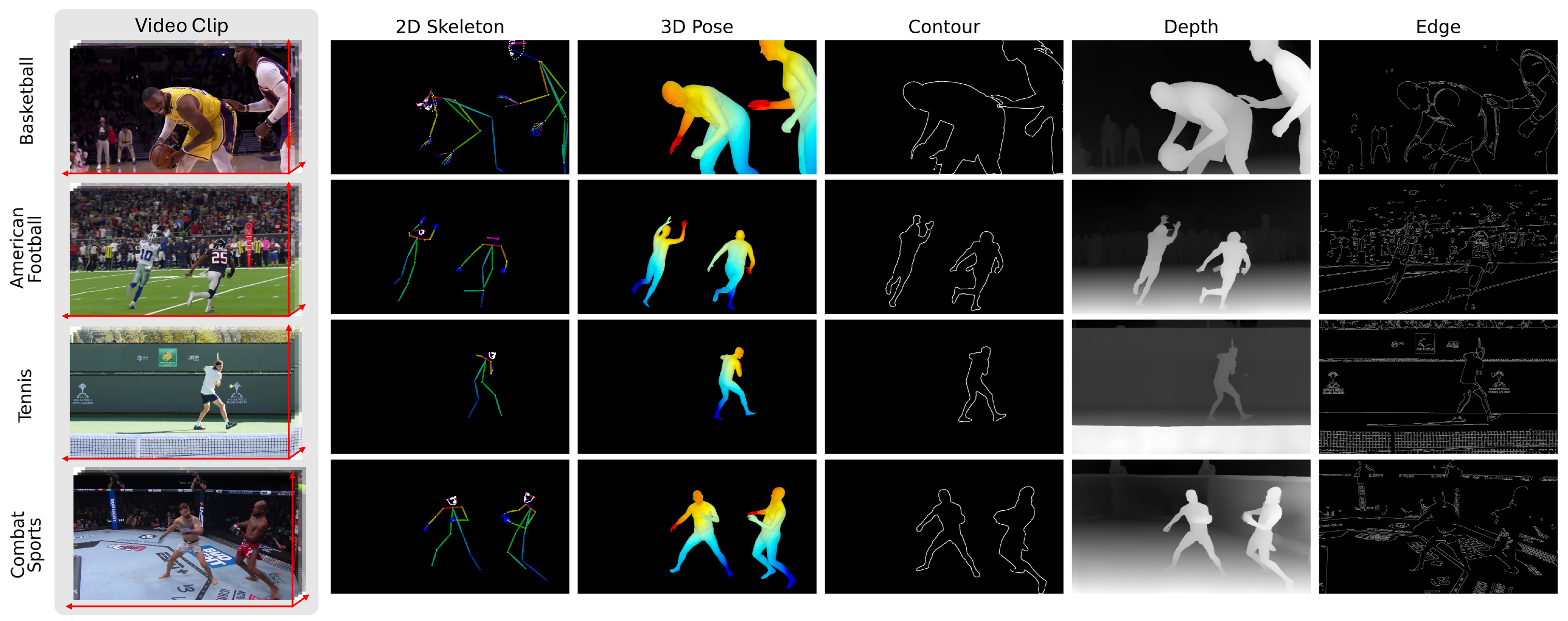}
  \caption{MetaSPS benchmark samples and aligned metadata visualizations.}
  \label{fig:metadata-vis}
\end{figure*}

Representative benchmark samples and their aligned metadata are shown in
Fig.~\ref{fig:metadata-vis}.

\FloatBarrier

\subsection{Metadata Extraction Pipeline}

\begin{figure*}[!htbp]
  \centering
  \includegraphics[width=\textwidth]{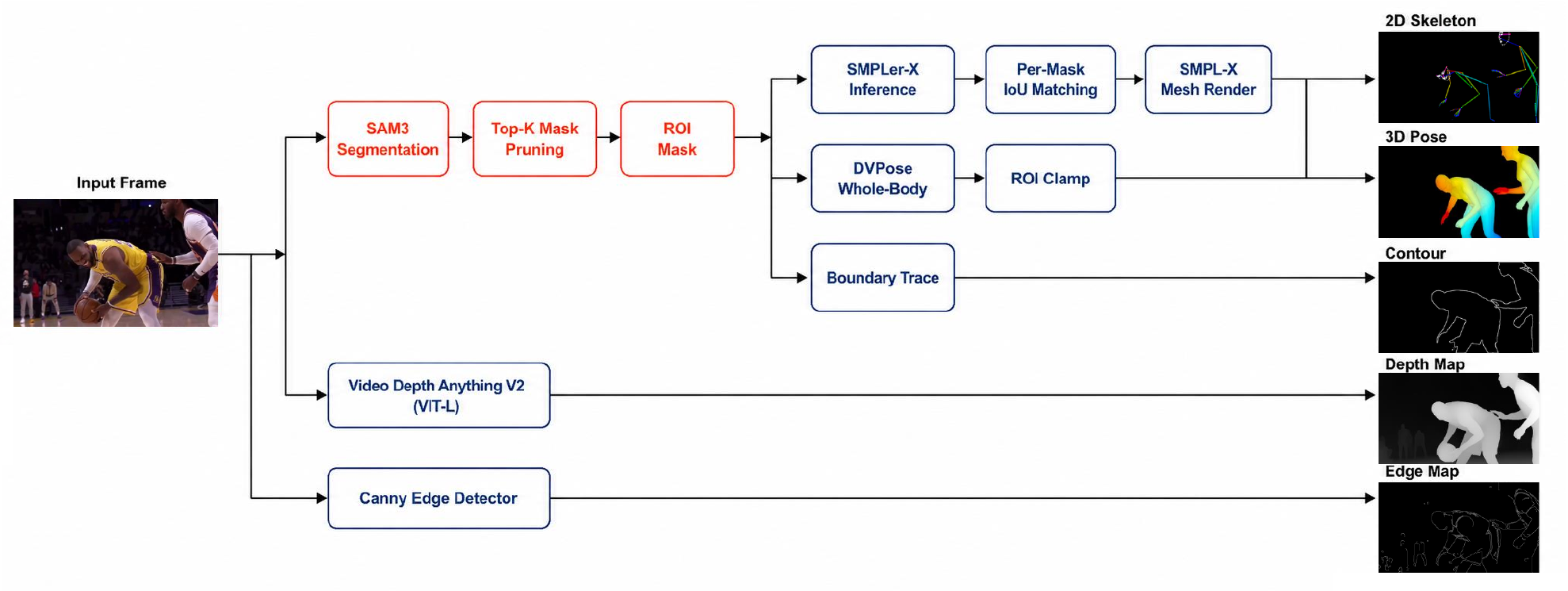}
  \caption{Overview of the metadata extraction pipeline used for MetaSPS.
  Each frame first passes through SAM3 to obtain sport-aware ROI
  masks, which are then used to guide SMPLer-X re-inference~\cite{cai2023smplerx},
  DWPose-based 2D~\cite{yang2023dwpose} skeleton rendering, SMPL-X surface
  rendering~\cite{pavlakos2019expressive}, and ROI contour extraction,
  while Video Depth Anything V2 and Canny edge extraction are applied to the
  full frame.}
  \label{fig:extraction_pipeline}
\end{figure*}

For every frame we extract five aligned metadata streams: 2D whole-body
skeletons, 3D body-surface pose renderings, sport-aware region-of-interest
(ROI) contours, monocular depth maps, and Canny edge maps. SAM3-derived ROI
masks are used as a hard prior for the 2D skeleton, 3D pose, and contour
streams; the depth and edge maps are computed full-frame without ROI
masking, so that background scene structure (court lines, ring posts, field
markings) remains available as a conditioning signal for downstream models.
All five streams are spatially aligned with the input frame at the original
$720 \times 1280$ resolution. The overall extraction workflow is summarized
in Fig.~\ref{fig:extraction_pipeline}, which shows how each decoded RGB
frame is routed through SAM3-guided ROI extraction, ROI-conditioned pose and
contour generation, and full-frame depth and edge estimation.

\FloatBarrier


\paragraph{SAM3 segmentation with top-$K$ pruning.}
For every frame we run SAM3~\cite{carion2025sam} with category-specific text
prompts: ``basketball player $\mid$ basketball'' (basketball), ``player''
(American football), ``tennis player $\mid$ tennis racket'' (tennis), and
``fighter'' (combat sports). When two prompts
are joined by ``$\mid$'' SAM3 is run in multi-prompt mode and we keep
detections from either prompt. Detections with confidence below $0.75$ are
discarded. SAM3 generally over-segments in cluttered sports scenes
(e.g.\ ``player'' returns the bench in football), so we apply a top-$K$
filter that keeps only the $K$ largest masks by foreground pixel count. Here,
$K$ is manually set after inspecting each video clip so that the retained
segments correspond only to the foreground players with the heavy motion that
we aim to model.

\paragraph{ROI-aware SMPLer-X re-inference on masked frames.}
SMPLer-X relies on a Faster R-CNN person detector that emits many false
positives in dense sports scenes (referees, fans, partial-body detections);
even when those false positives are filtered post-hoc by SAM3 IoU, the
SMPL-X mesh regression has already burned compute and the resulting bbox
list is hard to disambiguate. We instead apply the SAM3 ROI as a hard
image-level prior \emph{before} SMPLer-X is invoked. For each frame we
compute the masked image $I^{\mathrm{mask}}_i = I_i \odot M_i$, where $M_i$
is the post-prune SAM3 union mask binarized to $\{0, 1\}$ broadcast across
the three RGB channels and $\odot$ is element-wise multiplication. The
masked PNGs are written to a staging directory and re-fed to SMPLer-X's
whole-body inference (\texttt{smpler\_x\_h32}, ViT-Huge backbone)~%
\cite{cai2023smplerx}. Because all non-athlete pixels are now identically
zero, the bounding-box stage detects only the kept athletes, and SMPLer-X
regresses a clean set of SMPL-X parameters (root pose, body pose, two hand
poses, jaw and eye poses, shape betas, expression, translation) for each.
The output annotation directory \texttt{smplx\_annotations\_roi/<clip>/}
contains one \texttt{.npz} (mesh parameters) and one \texttt{.json}
(per-detection camera intrinsics and bounding box) per athlete per frame.

\paragraph{2D whole-body skeletons (DWPose, ROI-filtered).}
We obtain 2D pose estimates with DWPose accessed through the
\texttt{controlnet\_aux} wrapper, which composes a YOLOX-Large person
detector (mmdet 3.x) with an RTMPose-Large 384$\times$288 whole-body pose
estimator (mmpose 1.x) trained via the DWPose self-distillation recipe on
COCO-WholeBody and UBody. Each frame yields up to 134 keypoints per
detected person (17 body keypoints, plus a synthesized neck at the
shoulder midpoint, plus 6 feet, 68 face, and 2$\times$21 hand landmarks).
Keypoints with confidence below $0.3$ are discarded. We then assign each
DWPose detection to the SAM3 person mask whose visible-keypoint bounding
box has the highest IoU with the mask's bounding box; detections that fail
to overlap any mask are dropped. For each matched detection we render the
OpenPose-style skeleton (colored bone segments as thick line strokes, joint
disks, hand chains, face point cloud) on a black canvas, then apply a
pixel-level clamp using the corresponding SAM3 person mask so that any
skeleton pixel outside the segment is zeroed. The frame's final 2D
skeleton is the per-pixel maximum over the $K$ ROI-clamped renders.

\paragraph{3D body-surface pose render (SMPL-X, IoU-matched).}
For each frame we render the colored SMPL-X surface for every athlete in
the masked-frame annotation set from Step~2. We build a SMPL-X~\cite{pavlakos2019expressive}
\texttt{NEUTRAL} body model with face-contour vertices ($10{,}475$ vertices,
$20{,}908$ triangular faces), apply the per-vertex color palette from
\texttt{smplx\_color.pt} introduced by PoseFuse3D-KI~\cite{guo2025controllable},
forward the SMPL-X parameters on GPU to obtain world-space vertices,
project them through the SMPLer-X-estimated camera (focal length and
principal point read from the per-detection \texttt{.json}), and rasterize
with pyrender's EGL backend at the original frame resolution.

To assign each SAM3 mask to the correct SMPLer-X detection, we perform a
post-hoc IoU match against the raw mmdet bounding box. The
\texttt{bbox\_mmdet} field in each meta JSON is stored in $(x, y, w, h)$
format; we convert to normalized $(x_1, y_1, x_2, y_2)$ in $[0,1]^2$
before computing IoU against the bounding box of the SAM3 mask
($\mathrm{maskToBBox}(\cdot)$, normalized to the same coordinate frame).
For each SAM3 mask we pick the unused SMPLer-X detection with the highest
IoU; if no detection overlaps the mask at all we fall back to the
nearest-center detection so that a SAM3 mask is never silently dropped.
Each SMPLer-X detection is consumed at most once. The chosen per-athlete
renders are merged into a single canvas by a non-zero overwrite. We
deliberately do \emph{not} apply a per-pixel SAM3 clamp to the rendered
mesh, because the clamp truncates limbs (extended arms, kicking feet) that
legitimately extend beyond the binary silhouette, and -- in the
multi-person composite -- successive clamps would erase earlier athletes'
contributions.

\paragraph{Sport-aware ROI contours.}
The contour metadata is the external boundary of the post-prune SAM3
masks. For each per-person mask we extract the boundary with
\texttt{cv2.findContours}(\texttt{RETR\_EXTERNAL}, \texttt{CHAIN\_APPROX\_NONE})
and rasterize it with \texttt{cv2.drawContours} at a stroke width of 2
pixels in white on a black canvas. The frame's contour image is the
per-pixel maximum across the $K$ per-person contour renders, producing a
sparse structural cue that highlights human-and-equipment silhouettes
without retaining background texture. When no per-person masks are
available we fall back to the union mask. The output is a three-channel
RGB PNG.

\paragraph{Monocular depth map (full-frame).}
Per-frame relative depth is estimated with Video Depth Anything
V2~\cite{chen2025video} using the ViT-Large encoder, an internal input
size of $518$ pixels, a maximum-resolution cap of $1280$ pixels, and FP32
disabled (the default). Depth is computed over each clip's frame sequence
in temporal order so that the model's temporal-consistency layers
function as intended. The predicted relative-disparity output is
normalized to the $[0, 255]$ range and saved as a single-channel 8-bit
PNG at the original $720 \times 1280$ resolution. We do \emph{not} apply
the SAM3 ROI: full-scene depth preserves environmental geometry (depth
gradients of the court, sideline, ring), which is useful both as a
generative-model conditioning signal and as a benchmark resource.

\paragraph{Canny edge map (full-frame).}
Each RGB frame is converted to grayscale, smoothed by a Gaussian filter
(kernel $5 \times 5$, $\sigma{=}1.4$), and processed with the Canny edge detector~\cite{canny2009computational} using hysteresis thresholds $T_1{=}50$ and
$T_2{=}150$. The output is a binary edge image at the original frame
resolution. As with depth, no SAM3 ROI is applied here: the unfiltered
Canny response retains background structural cues (court / field
markings, ring posts, on-screen graphics) that downstream conditioning
may exploit.

\paragraph{Pipeline orchestration and reproducibility.}
All extractors are deterministic
given fixed input frames, model checkpoints, and the parameters listed
above (SAM3 score threshold $0.75$ and per-clip top-$K$; DWPose YOLOX-L /
RTMPose-L checkpoints; SMPLer-X-H32 + Faster R-CNN COCO checkpoints;
Video Depth Anything ViT-L; the Canny edge detector / Gaussian parameters listed
above). The figure renderer and downstream training loaders read
the same manifest to guarantee that what is shown in
Fig.~\ref{fig:metadata-vis} is exactly what is consumed downstream.

\section{Broader Impacts}
\label{sec:broader_impacts}

MetaVSR aims to improve bitrate-efficient video restoration for practical television and streaming scenarios. Its potential positive impacts include improving perceived video quality under bandwidth-limited delivery, reducing unnecessary transmission cost, and enabling better viewing experiences on high-resolution displays without requiring native high-resolution streams.

At the same time, improved generative video restoration may also raise risks if used to enhance misleading, manipulated, or copyright-sensitive video content. Because MetaVSR is designed for sender--receiver restoration rather than open-ended video generation, its intended use is limited to reconstructing videos with access to the original sender-side metadata. We will release the benchmark, code, and metadata pipeline with documentation, license information, and research-use guidance to encourage responsible use.

\end{document}